\PassOptionsToPackage{unicode}{hyperref}
\PassOptionsToPackage{hyphens}{url}
\PassOptionsToPackage{dvipsnames,svgnames,x11names}{xcolor}
\documentclass[
  11pt]{article}
\usepackage{amsmath,amssymb}
\usepackage{iftex}
\ifPDFTeX
  \usepackage[T1]{fontenc}
  \usepackage[utf8]{inputenc}
  \usepackage{textcomp} 
\else 
  \usepackage{unicode-math} 
  \defaultfontfeatures{Scale=MatchLowercase}
  \defaultfontfeatures[\rmfamily]{Ligatures=TeX,Scale=1}
\fi
\usepackage{lmodern}
\ifPDFTeX\else
\fi
\IfFileExists{upquote.sty}{\usepackage{upquote}}{}
\IfFileExists{microtype.sty}{
  \usepackage[]{microtype}
  \UseMicrotypeSet[protrusion]{basicmath} 
}{}
\makeatletter
\@ifundefined{KOMAClassName}{
  \IfFileExists{parskip.sty}{%
    \usepackage{parskip}
  }{
    \setlength{\parindent}{0pt}
    \setlength{\parskip}{6pt plus 2pt minus 1pt}}
}{
  \KOMAoptions{parskip=half}}
\makeatother
\usepackage{xcolor}
\usepackage[margin=2.1cm]{geometry}
\usepackage{longtable,booktabs,array}
\usepackage{calc} 
\usepackage{etoolbox}
\makeatletter
\patchcmd\longtable{\par}{\if@noskipsec\mbox{}\fi\par}{}{}
\makeatother
\IfFileExists{footnotehyper.sty}{\usepackage{footnotehyper}}{\usepackage{footnote}}
\makesavenoteenv{longtable}
\usepackage{graphicx}
\makeatletter
\def\maxwidth{\ifdim\Gin@nat@width>\linewidth\linewidth\else\Gin@nat@width\fi}
\def\maxheight{\ifdim\Gin@nat@height>\textheight\textheight\else\Gin@nat@height\fi}
\makeatother
\setkeys{Gin}{width=\maxwidth,height=\maxheight,keepaspectratio}
\makeatletter
\def\fps@figure{htbp}
\makeatother
\providecommand{\tightlist}{%
  \setlength{\itemsep}{0pt}\setlength{\parskip}{0pt}}
\usepackage{etoolbox}
\AtBeginEnvironment{longtable}{\small\setlength{\tabcolsep}{4pt}}
\usepackage{float}
\usepackage{needspace}
\ifLuaTeX
  \usepackage{selnolig}  
\fi
\IfFileExists{bookmark.sty}{\usepackage{bookmark}}{\usepackage{hyperref}}
\IfFileExists{xurl.sty}{\usepackage{xurl}}{} 
\hypersetup{
  pdftitle={From Trial Counts to Evidence: Effective Sample Sizes and a Reporting Standard for Real-Robot VLA Benchmarks},
  pdfauthor={Zimo Li},
  colorlinks=true,
  linkcolor={Maroon},
  filecolor={Maroon},
  citecolor={Blue},
  urlcolor={Blue},
  pdfcreator={LaTeX via pandoc}}

\title{From Trial Counts to Evidence: Effective Sample Sizes and a Reporting Standard for Real-Robot VLA Benchmarks}
\usepackage{etoolbox}
\makeatletter
\providecommand{\subtitle}[1]{
  \apptocmd{\@title}{\par {\large #1 \par}}{}{}
}
\makeatother
\author{Zimo Li}
\date{2026-12-23}

\begin{document}
\maketitle

\begin{center}\small
Mechanical Engineering and Robotics, Guangdong Technion -- Israel Institute of Technology\\
Embodied Evaluation Observatory \textbullet\ li26225@gtiit.edu.cn
\end{center}

\section{Abstract}\label{abstract}

A robot benchmark reports a number of trials, and the reader supplies a binomial standard error. PhAIL v1.0 makes that inference checkable: four vision-language-action policies, four objects, one blind randomised protocol, with per-item placement timestamps released, so the clustering behind every reported rate can be measured rather than assumed. Measured per cell, a clustered rate carries 1.5--3.4 times fewer independent observations than its trial count: the intraclass correlation of ``item completed by $\tau$'' within an episode is 0.09--0.34 at $\tau = 60$ s (median 0.21), so a cell reporting 225--240 operations carries 72--139 independent ones, and a 30-episode cell the precision of 9--20 episodes. The same 594 episodes then support four intraclass correlations --- 0.66--0.71 on raw inter-operation time, 0.284 on the interval-level binary outcome, 0.198 on the item-level one, and 0.080 with cells as clusters --- so $\rho$ is not a property of a benchmark, and a design effect means nothing until it names its clock, its cluster and its estimand. Three tools follow: a saturation law $n_{\mathrm{eff}} \to 1/\rho$ with a cost-aware optimal episode length $J^{*} = \sqrt{(c_0/c_1)(1-\rho)/\rho}$; a budget rule with every input printed (median 311 episodes per cell for a five-point two-arm difference, against 127 if operations were independent); and a reporting standard --- a per-cell rate is read at $n_{\mathrm{eff}}$, not at $N$ --- written in four rungs, so that a benchmark without per-trial rows can comply at the level its artifacts allow. A calibrated partial reproduction of PhAIL's sample-efficiency experiment reproduces the ordering of the two metrics on close pairs but not the published levels.

\section{1 Introduction}\label{introduction}

A benchmark that reports 240 operations is reporting a unit count, not an amount of evidence. The two coincide only if
operations are independent, and in a real-robot evaluation they are not: up to eight items are moved in one episode, by
one policy, on one fixture, in one sitting. The gap between the count and the evidence is the design effect, and it is
the difference between a ranking a reader can trust and one that a binomial standard error flatters. Every per-cell rate
can therefore ship with its effective count, and we use PhAIL --- the first benchmark we know of whose released
artifacts are complete enough to compute that count rather than assume it --- as the worked case. Nothing here proposes
a policy: every number below is computed from released artifacts by the code in the reproduction package, and the
reporting rule the measurement implies is stated as an arithmetic consequence rather than as a request.

The gap is normally invisible, because normally the per-trial data that would reveal it is not published. PhAIL v1.0
\cite{phail2026} is the exception. It scores four publicly available policies --- Physical Intelligence Open \(\pi_{0.5}\),
NVIDIA GR00T N1.6, ACT, and Hugging Face SmolVLA --- on four objects (Towels, Wooden spoons, Scissors, Batteries), up to
eight scored items per episode, blind and randomised, on one Franka FR3 fixture; and it releases the per-item placement
timestamps and the reviewed annotations behind every number. Clustering can be measured here rather than assumed.

This paper is a companion to that benchmark: not a correction of it, and not an audit of its sample size. PhAIL's
appendix H already reports a raw-time intracluster correlation of 0.66--0.71 and calibrates a cluster design effect
\(D \approx 2.25\) for its distributional statistic; appendix J already calibrates three null setups and reports a mean
rejection rate of 0.060 at \(\alpha = 0.05\). What is missing is the step from those aggregate calibrations to the
per-cell, per-metric quantities an author needs when deciding how many episodes to run, and to a statement of what the
numbers are \emph{about}. That step is this paper.

Contributions:

\begin{enumerate}
\def\labelenumi{\arabic{enumi}.}
\tightlist
\item
  \textbf{A reporting rule, and the first benchmark able to meet it.} A per-cell rate is not yet evidence until it
  carries \(n_{\text{eff}}\) beside \(N\); this follows from the arithmetic of §3 and is not a policy proposal. PhAIL is
  the demonstration case because its artifacts permit an exact computation of the column, and the rule is written to be
  portable to benchmarks that cannot yet compute it, in four rungs: exact computation from per-trial rows, exact
  computation from per-cluster counts, retrospective estimation from a cluster-robust standard error and the cluster
  count, and a certified floor of \(k\) where none of the above is available (§5.1).
\item
  \textbf{Per-cell binary ICC, measured directly.} For each of the 16 (model, object) cells we estimate the ICC of
  ``item completed by \(\tau\)'', clustered by episode, with a 2,000-replicate episode bootstrap. At \(\tau = 60\) s the
  16 estimates span 0.093--0.336 (median 0.207, mean 0.198), the design effect spans 1.5--3.4, and a nominal 30-episode
  cell carries 9--20 effective episodes. This is, as far as we can tell, the first direct per-cell measurement of a
  binary operation ICC in a real-robot VLA benchmark; it agrees with PhAIL's independently calibrated \(D \approx 2.25\)
  to within 6\%, which is convergent validity rather than a discovery claim.
\item
  \textbf{Estimand specificity, demonstrated inside one benchmark.} The same episodes yield 0.66--0.71 on raw interval
  time, 0.284 on the interval-level binary outcome, 0.198 on the item-level binary outcome, and 0.080 when cells are the
  clusters. Each is correctly computed and each answers a different question. We give the triple that must be fixed
  before a design effect means anything --- trial unit, cluster unit, estimand --- and show that the four readings imply
  budgets differing by a factor of 1.5--3 depending on which pair is compared (2.39 against 1.56 in design effect for
  the two binary readings at \(J = 8\), and 5.6--6.0 against 2.4 between the raw-time reading and the item-level one).
  Two of those differences are not of the same kind: changing the cluster changes the variance decomposition itself,
  whereas the weighting difference inside a fixed clustering is the cluster-randomised-trial contrast between a
  participant-average and a cluster-average estimand, which we test rather than assert (§4.3).
\item
  \textbf{A saturation law and a cost-aware episode length.} \(n_{\text{eff}} = J/(1+(J-1)\rho)\) rises to \(1/\rho\) no
  matter how long the episode. Adding a reset cost \(c_0\) and a per-item cost \(c_1\) makes the optimum interior:
  \(J^{*} = \sqrt{(c_0/c_1)(1-\rho)/\rho}\), which at \(\rho = 0.2\) and \(c_0/c_1 = 4\) is four items per episode ---
  about 11\% less wall clock than the current protocol for the same information.
\item
  \textbf{A budget rule with the inputs printed.} Episode requirements follow from the two-proportion formula composed
  with the design effect. At \(\delta = 5\) percentage points, 80\% power and the measured per-cell \(p\) and \(\rho\),
  the median is 311 episodes per cell (range 42--550) against 127 if operations were independent. We print every input,
  give a worked example, and separate three estimands that are routinely conflated: a \(\pm 5\) pp Wilson interval on
  one arm needs about 380 \emph{rollouts}; a paired McNemar test needs 600--1500 \emph{paired} rollouts per cell; our
  311 is an unpaired two-arm \emph{episode} count at a 35\% base rate.
\item
  \textbf{A calibrated partial reproduction.} Reproducing PhAIL's sample-efficiency experiment with the design-effect
  variance and our own metric definitions, the metric \emph{ordering} replicates on close pairs and the levels do not
  (0.61/0.56 against 0.55/0.66 for the binary test; 0.68 against 0.90 for macro-KS). A same-model split puts the Type-I
  error of the binary test at 0.040--0.070 (mean 0.051) and of the permutation macro-KS at 0.050--0.075 (mean 0.059)
  with \(B = 999\) --- and at 0.01--0.10 in the first pass, where a 1/51 \(p\)-grid caps the attainable rate at 0.039.
  Both nulls are calibrated to the same order, so the remaining 0.22 is attributable to the two statistics' definitions
  and levels rather than to null construction. The metric comparison itself turns out to be a distance interaction
  rather than a crossing at a budget: on close pairs macro-KS leads at every budget tested, on far pairs the binary
  threshold saturates by \(N = 20\), and the six-pair average that crosses near 20--30 mixes the two. The lead is real
  and the ceiling is not: on close pairs the KS curve reaches 0.75 at \(N = 60\) and never 0.80, so the published
  close-pair \(N_{0.8} \le 30\) does not reproduce at any budget we ran. The recommendation is therefore conditional on
  the pair and on the budget, not ``use KS'' (§4.5, Table 6).
\end{enumerate}

The scope is deliberately narrow. No robot was run, no policy retrained, no video re-annotated. Everything below is recomputed from the released artifacts: the operator ground-truth table, the reviewed annotations and the classifier timestamps.

A parallel failure is documented in agent evaluation: Liu \cite{liu2026silent} re-derives the
run-time instrument of two public leaderboards from their released artifacts alone and finds
four errors --- a cost column that double-counts nested calls, a grader that scores only about
half the episodes, trajectories that inherit the grader's own replayed actions, and a re-grade
that is not version-stable --- each producing a plausible number and moving an ordering with no
visible sign. Those failures are in the code that produces the number; the failure measured
here is in the inference that reads it. A pipeline can grade every episode, count every call
once, tag every action and pin every version, and still report \(N\) trials that overstate the
evidence by the design effect, because the trials nest. The two layers are complementary:
Liu's checks expose the instrument, and the effective-size column exposes what the instrument's
output is worth.

\section{2 Data}\label{data}

\subsection{2.1 The PhAIL v1.0 release}\label{the-phail-v1.0-release}

PhAIL asks one policy to move up to eight items from a transparent source tote into a grey target tote, with four object
orders (Towels, Wooden spoons, Scissors, Batteries) and a blind, randomised protocol. Four policies are scored: Open
\(\pi_{0.5}\), GR00T N1.6, ACT, SmolVLA.

We use the public release artifacts: the operator ground-truth table \texttt{episode\_summary.csv}, the reviewed manual
annotations under \texttt{annotations/}, and the stage-2 classifier candidates \texttt{candidates.jsonl} (27,776
candidate events). Our snapshot holds 666 episodes. Two exclusions and one bookkeeping difference:

\begin{itemize}
\tightlist
\item
  \textbf{USB-C Boxes.} 72 episodes are a fifth internal object, a four-item order outside the published four-object
  protocol. Removing them leaves \textbf{594 episodes} and \textbf{4,432 scored item operations}.
\item
  \textbf{Bookkeeping.} The dashboard, generated from a later commit, counts 599 VLA rollouts. The five-rollout
  difference is exactly the episodes added between the two commits (GR00T +1, OpenPI +2, SmolVLA +2); all numbers here
  are computed on the 594-episode snapshot, and this is stated wherever a published count is quoted.
\item
  \textbf{Record consistency.} 171 episodes have an operator success count different from the number of recorded
  placement timestamps, and all 171 sit in the manually reviewed cohort; 14 have more timestamps than items. Neither
  affects the ICC, which is computed from the operator's count and the timestamps as recorded, but both are reported so
  a reader can rebuild the queue.
\end{itemize}

Outcomes: 468 ``Ran out of time'', 48 ``Fail'', 39 ``Success'', 27 ``Safety'', 12 ``Stalled''. Full-task success is rare
(6.6\% of episodes), so the informative signal is per-operation, which is how PhAIL reports it. 399 of 594 episodes
carry reviewed manual annotations --- the messy cohort of partial successes, drops and edge cases --- and the remaining
195 use classifier timestamps or the operator's zero.

Per-cell sizes are 26--47 episodes, 4--8 items per episode (mean 7.5) and 192--404 scored items per cell. Every cell has
at least 26 episodes, which is enough for a median ICC to be visible and not enough for a per-cell ranking; §4.1 and §6
carry that caveat.

\section{3 Methods}\label{methods}

\subsection{3.1 What one operation is, and which clock it sits
on}\label{what-one-operation-is-and-which-clock-it-sits-on}

PhAIL's primitive is not the item; it is the \emph{inter-operation interval}. The released pipeline converts each
episode into a list of \((T, \text{event})\) pairs: \(T\) is the time from the previous placement to this one, the final
unplaced items enter as a right-censored tail, items whose failure mode is a hard failure enter as ghost events at
\(T = \infty\), and placements closer than 0.3 s are merged as one multi-grip operation. The KM curve over these pairs
is what the published \(F(\tau)\) is computed from.

Two clocks therefore exist in the same data, and they are not interchangeable:

\begin{itemize}
\tightlist
\item
  \textbf{Item clock.} Denominator = scored items. \(y_i = 1[\text{item } i \text{ completed by } \tau]\). This answers
  ``how much of the order is done within \(\tau\)'', bounded above by the item count.
\item
  \textbf{Interval clock.} Denominator = inter-operation intervals, censored tail and ghosts included.
  \(y = 1[T \le \tau]\). This answers ``how fast are the placements'', and its base rate is high even for a policy that
  never finishes, because the intervals it does produce are short.
\end{itemize}

Our headline metric is the item clock, because ``fraction of the order completed'' is what a reader of a leaderboard thinks is being reported. That belief is not what the board prints: PhAIL's own Reliability definition runs over inter-operation intervals (§4.3), so the item clock and the leaderboard number are different quantities. The headline here deliberately takes the completed fraction --- the quantity a reader is interpreting --- and §4.3 reports the interval clock beside it rather than letting the two pass as one. Its denominators are truncated, not imputed: a cell's item clock counts
\(j \le \min(m_i(\tau), J_i)\) where \(J_i\) is the number of items the episode was scored on (four to eight in this
release, mean 7.5, with truncation at \(\tau\) only shortening the list) and \(m_i(\tau)\) the items the episode's
timestamps actually reach before \(\tau\). Fourteen records in the corpus carry more timestamps than items (a duplicate
placement, a re-grasp); those extra timestamps are dropped by the same rule rather than scored as failures, and they
change no cell's rate by more than a rounding step. Where we use the interval clock --- for the estimand comparison in
§4.3 and the reproduction in §4.5 --- we say so, and we do not call either of them \(F\) without its clock attached.

\subsection{3.2 The estimator, and what happens at the boundary}\label{the-estimator-and-what-happens-at-the-boundary}

\(\rho\) is a one-way ANOVA intraclass correlation, ICC(1), with episodes as clusters and the binary operation outcome
as the unit. For clusters of unequal size we use the \(n_0\)-corrected form

\[\rho = \frac{\mathrm{MSB} - \mathrm{MSW}}{\mathrm{MSB} + (n_0 - 1)\,\mathrm{MSW}}, \qquad n_0 = \frac{1}{m-1}\left(N - \frac{\sum_i n_i^2}{N}\right),\]

with \(\mathrm{MSB}\) the between-episode and \(\mathrm{MSW}\) the within-episode mean square, \(m\) episodes and \(N\)
operations. A cluster of \(J\) trials has design effect \(\mathrm{deff} = 1 + (J-1)\rho\), so that one cluster carries
\(J/\mathrm{deff}\) effective trials; a cell of \(N\) trials carries \(N/\mathrm{deff}\), and \(N/\mathrm{deff}\) is
the only form the effective-size column admits (ERS-2) \cite{eldridge2012}. The two agree only when the cell
is a single cluster, and printing the per-cluster reading beside an \(N\)-based rate mixes units, so this
report keeps them apart: \(J/\mathrm{deff}\) where the object is one cluster (\S4.2), \(N/\mathrm{deff}\)
where the object is a cell (Table 1). In the corpus \(J\) is not constant --- truncation and early exits give
5.75--8 attempted items per episode --- so two cluster sizes are in play and the two tables use different ones. Table 1's \(\mathrm{deff}\) uses \(n_0\), the equivalent balanced size for a cell of \(m\) unequal clusters; the budget rule of §4.6 uses the raw mean items per episode, because that is the quantity an episode's cost is actually incurred on (Table 8 prints it, which is why its \(J\) column runs 5.8 to 8.0). Across the sixteen cells the two differ by at most 0.03 items and 0.003 in \(\mathrm{deff}\), which is below the second decimal at which \(\mathrm{deff}\) is printed, so a reader who recomputes the column from a reported \(J\) (ERS-2's \texttt{units.J}) lands within one unit of the third decimal. Table 1's \texttt{Items} column is the total number of scored items in the cell, not a cluster size, and the estimator's cluster size is the \(n_0\) above. Where a nominal 30-episode cell is quoted it is \(30\,n_0\) operations, and where a heading says \(J = 8\)
the cell is balanced.

Intervals come from a 2,000-replicate bootstrap that resamples episodes with replacement and recomputes the whole
estimator, so the interval carries the between-episode spread rather than a delta-method approximation.

\textbf{The boundary.} If every operation in a cell has the same outcome, \(\mathrm{MSB} = \mathrm{MSW} = 0\) and the
ratio is \(0/0\). Two conventions exist in the wild --- force \(\rho = 1\) (all variance is between clusters) or force
\(\rho = 0\) (no variance, so no correction) --- and they are opposite. We adopt a third: \textbf{a cell with a constant
outcome is flagged degenerate, \(\rho\) is reported as undefined, and it is excluded from every pooled statement}. In
PhAIL no cell is constant at \(\tau = 60\) s; at \(\tau = 30\) s two SmolVLA cells approach the boundary and are flagged
where they occur. The same \(0/0\) appeared in a released audit pipeline under the \(\rho = 0\) convention, where it
read as ``20 attempts, full information''; that pipeline's export now carries an estimand label and publishes such
strata as undefined (EEO-Archive, errata 2026-12-06, merged onto the published freeze \texttt{v2026.11.30} as
\texttt{e41fa9f} and released as tag \texttt{errata-2026-12-06-icc-estimand}; the fix is \texttt{203b7bc}, and the
fixture refresh it depends on is split out as \texttt{13ad8c0}).

\subsection{3.3 Estimand specificity}\label{estimand-specificity}

\(\rho\) is not a property of a benchmark. It is a property of a triple: the \emph{trial unit} (what counts as one
observation), the \emph{cluster unit} (what is assumed exchangeable within), and the \emph{estimand} (what number the
resulting rate is supposed to describe). Fix any two and the third can still change the answer.

PhAIL supplies a clean demonstration, because all four readings below come from the same 594 episodes and the same
operators' counts:

\begin{itemize}
\tightlist
\item
  \textbf{Interval time, episodes as clusters} (PhAIL's own appendix H): \(\rho = 0.66\)--\(0.71\). Episodes differ
  enormously in pace, so interval times within an episode are highly correlated.
\item
  \textbf{Interval-level binary, episodes as clusters} (§4.3): \(\rho = 0.284\) at \(\tau = 60\) s. Thresholding at
  \(\tau\) collapses the pace spread, removing variance at both ends of the distribution.
\item
  \textbf{Item-level binary, episodes as clusters} (§4.1): \(\rho = 0.198\). The item clock averages over up to eight
  scored items per episode, so one slow placement moves the rate less than a whole-episode pace does.
\item
  \textbf{Item-level binary, cells as clusters} (§4.3): \(\rho = 0.080\). Here the between-cluster term is the spread of
  cell means --- model competence and object difficulty --- which is the signal a leaderboard exists to measure, not
  nuisance clustering.
\end{itemize}

The last two differ by a factor of 2.5 in \(\rho\) and 1.53 in design effect (2.39 against 1.56 at \(J = 8\)) while
describing the same data; the first and the last differ by a factor of 8. A design effect quoted without its triple is
not a measurement, it is a rumour. In particular, ``\(N\) trials buy \(n_{\text{eff}}\) independent observations'' is
only meaningful relative to an estimand: for a per-cell rate the cluster is the episode; for a population average over
tasks the cluster is the cell, and precision about that average is bought by sampling more cells rather than more
attempts inside one.

\textbf{This is not a distinction PhAIL invented, and the field already has the vocabulary for it.} A cluster-randomised
trial has the same shape --- a unit of observation nested inside a randomised group --- and a decade of work on trial
estimands settled the corresponding question: a trial can target a \emph{participant-average} effect, which weights
every participant equally, or a \emph{cluster-average} effect, which weights every cluster equally \cite{kahan2023}. The two
coincide when the cluster size is unrelated to the outcome and diverge when it is not --- the condition the trial
literature calls informative cluster size \cite{kahan2023,kahan2024,blette2026}. Our operations are their participants and our episodes are their
clusters; the (model, object) cell sits one level above the cluster and is a stratum, not a cluster --- until the
cross-cell reading of §4.3 makes it one, at which point the episode, not the operation, becomes the participant. The
mapping is therefore three levels and must be done level by level: operation (participant) \(\subset\) episode (cluster)
\(\subset\) cell (stratum, or cluster if the estimand is a population average over tasks). The per-cell rate is a
participant-average quantity with the operation as participant: each operation counts once inside its episode. The
leaderboard average is a cluster-average quantity with the cell as cluster: each cell counts once, and its
participant-level counterpart would weight cells by their episode count. PhAIL's readings are therefore not four
arbitrary numbers but a partition of a 2.5× range. That gap, however, is \emph{not} the weighting difference the trial
literature means: changing the cluster from episode to cell changes what the between-cluster variance is computed over,
and with it the variance decomposition itself (§4.3). What those papers do supply is (i) the vocabulary for naming the
two readings, and (ii) a testable prediction that a difference of this kind, produced by \emph{weighting within a fixed
clustering}, should appear only when cluster size is informative. Section 4.3 runs that test, and it separates the two
clocks.

The vocabulary buys something the internal demonstration could not: it turns a descriptive statement about one benchmark
into a prediction that can be checked on the data. Within a fixed clustering, the size-weighted analysis (ANOVA ICC, or
independence estimating equations) estimates the participant-average quantity and the equal-weighted analysis of cluster
means estimates the cluster-average one; the two separate only when cluster size carries information about the outcome
\cite{kahan2023,kahan2024}. Our item clock's cluster size is set by protocol and our interval clock's is an outcome, so the prediction is
asymmetric: the item clock should show the two analyses agreeing, the interval clock should not. Section 4.3 reports the
two, and the separation is 0.006 and 0.096 respectively. That also gives the standard a clause with an external
authority behind it: a rate should declare whether it is a participant-average or a cluster-average quantity, because
the two are not interchangeable and neither is ``the'' rate.

\subsection{3.4 Reproduction and calibration design}\label{reproduction-and-calibration-design}

We replicate PhAIL's sample-efficiency design: six model pairs, \(N \in \{10, 20, 30, 40, 60\}\) episodes per cell drawn
with replacement (for \(N = 40\) and \(N = 60\) this exceeds some cells' episode counts, which is deliberate and is how
the published experiment is built), 200 outer trials --- 100 for the \(B = 999\) macro-KS rerun that supplies Table 6,
Table 7's second KS row and Figure 4, a smaller draw taken because each trial costs 999 permutations. Each trial draws
episodes once and evaluates every metric on the same draw, so differences between metrics are not differences between
samples. Three metrics:

\begin{itemize}
\tightlist
\item
  \textbf{Item-clock binary}, \(1[\text{item completed by } \tau]\) with \(\tau \in \{30, 60, 120\}\) s, tested with a
  two-proportion \(z\) using the design-effect variance and the cell-level \(\rho\) at the same \(\tau\).
\item
  \textbf{Interval-clock binary}, \(1[T \le \tau]\), same test with the interval-level \(\rho\).
\item
  \textbf{Macro-KS}: per object, the KS distance between the two arms' Kaplan--Meier curves over inter-operation times
  (the ghost convention of §3.1, so a never-placed item enters as censoring), evaluated on a 0--240 s grid and averaged
  over the four objects; the \(p\)-value comes from a pooled-resample episode permutation --- within each object the two
  arms' episodes are pooled and re-split, the macro distance is recomputed from the same draw, and
  \(p = (1+\#\{d^{*} \ge d\})/(B+1)\) with \(B = 999\). The first pass used \(B = 50\); the grid, not the null, was what
  that pass measured (§4.5), and both runs are in the reproducibility package.
\end{itemize}

\(\tau = 120\) s is included because the published efficiency experiment runs at 120 s; our earlier
\(\tau \in \{30, 60\}\) grid was not the published grid. There is no truncation above 120 s: a never-placed item
contributes a censored tail, not an event.

Two calibration checks accompany the detection rates. \textbf{Type-I}: for each policy, each (model, object) cell is
split into two equal pseudo-arms drawn from the same policy, the full test runs on the split, 400 times per cell for the
binary rows and 200 for the macro-KS rows, and the rejection rate at \(\alpha = 0.05\) is the empirical size.
\textbf{Variance-method decomposition}: the same drawn episodes are tested twice, once with the analytic design-effect
variance and once with a pooled-resample cluster bootstrap (200 draws), so a difference in detection rate can be
attributed to the variance method rather than to the level of the metric.

\subsection{3.5 From measurement to budget}\label{from-measurement-to-budget}

For a two-arm comparison at difference \(\delta\), significance \(\alpha\) and power \(1-\beta\), the number of
independent operations per arm is \(n_{\text{ops}} = 2(z_{1-\alpha/2}+z_{1-\beta})^2\,p(1-p)/\delta^2\), and the number
of episodes is

\[n_{\text{episodes}} = \frac{n_{\text{ops}}\cdot \mathrm{deff}}{J} = \frac{n_{\text{ops}}\,[1+(J-1)\rho]}{J}.\]

Every quantity on the right is a column of Table 8. The episode length \(J\) is itself a design choice, and §4.2 shows
it has an interior optimum once reset cost is counted.

\section{4 Results}\label{results}

\subsection{4.1 What a reported cell count is worth}\label{what-a-reported-cell-count-is-worth}

The 16 per-cell estimates at \(\tau = 60\) s range 0.093 (SmolVLA, Scissors) to 0.336 (GR00T, Wooden spoons), median
0.207, mean 0.198. Reading a cell's trial count as its evidence overstates the evidence by 1.5--3.4 times; the table
prints the corrected quantity next to the reported one. Averages are taken on Fisher's \(z\) scale and back-transformed,
because the sampling distribution of \(\rho\) is skewed and \(z\) is the variance-stabilising transform for
correlation-like quantities; on this data the arithmetic and back-transformed-\(z\) means agree to within 0.01, so the
choice moves no budget, but the \(z\) scale is the one that supports the upper-bound construction used below. Per policy
(back-transformed from \(z\)): OpenPI 0.214, ACT 0.226, GR00T 0.199, SmolVLA 0.160; per object: Spoons 0.297, Batteries
0.203, Scissors 0.172, Towels 0.124. A policy spread of 0.07 is small next to the sampling uncertainty of a single cell
(95\% interval width about 0.2 at 26--47 episodes). At the modal \(J = 8\),
\(\mathrm{deff} = 1 + 7 \times 0.198 = 2.39\), so a cell reporting 240 operations carries about 100 independent ones,
and a 30-episode cell carries the precision of 12.5 episodes' worth. Table 1 prints the cell-by-cell values, with the
completion rate \(p\) alongside \(\rho\): the two are not independent, since a binary ICC is bounded by the marginal
rate, and a reader comparing a low-\(p\) cell with a high-\(p\) cell is comparing different ceilings.

\begin{figure}[H]
\centering
\includegraphics[width=0.68\textwidth]{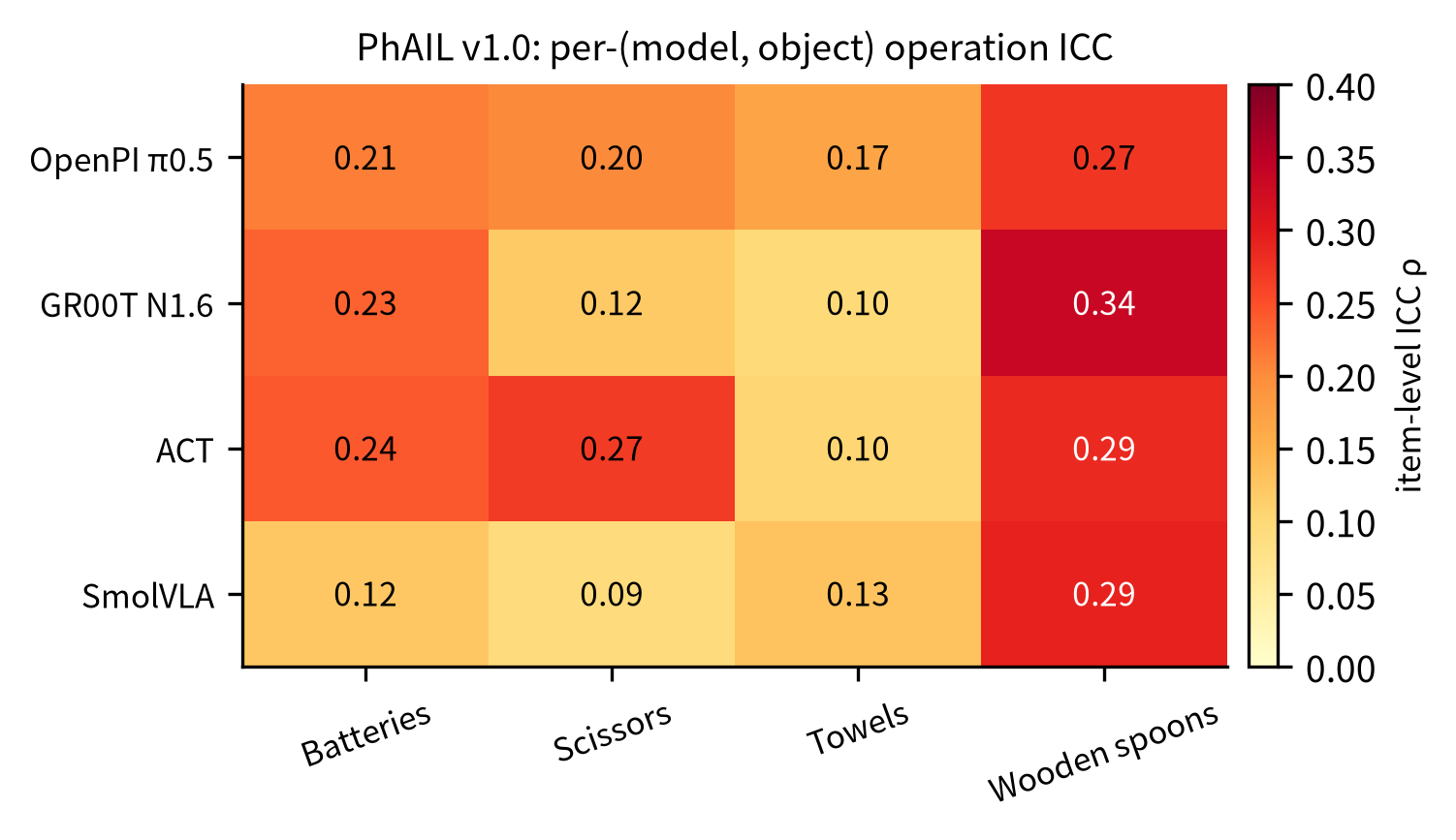}
\caption{Per-cell operation ICC for PhAIL v1.0 at τ = 60 s. Values are one-way ICC(1) with episodes as clusters; 95\%
CIs in results/phail\_icc.csv.}
\end{figure}

\needspace{12\baselineskip}
\textbf{Table 1.} Per-cell ICC at \(\tau = 60\) s, design effect, and effective operations for the full cell and for a
nominal 30-episode cell. ``Spoons'' = Wooden spoons; \(p\) is the completion rate at \(\tau = 60\) s; \(\rho\) is the
point estimate, while the budget clause of §4.1 and the design column of Table 2 use the upper 95\% bound printed here
in the CI column (full columns in \texttt{results/phail\_icc.csv}).
\nopagebreak[4]

\begin{longtable}[]{@{}llllllllll@{}}
\toprule\noalign{}
Model & Object & Episodes & Items & p & ρ & 95\% CI & deff & n\_eff, full & n\_eff, 30-ep \\
\midrule\noalign{}
\endhead
\bottomrule\noalign{}
\endlastfoot
ACT & Batteries & 36 & 288 & 0.177 & 0.241 & 0.09--0.40 & 2.69 & 107 & 89 \\
ACT & Scissors & 37 & 264 & 0.224 & 0.268 & 0.17--0.37 & 2.64 & 100 & 81 \\
ACT & Towels & 47 & 272 & 0.265 & 0.103 & 0.01--0.19 & 1.49 & 182 & 116 \\
ACT & Spoons & 31 & 248 & 0.343 & 0.285 & 0.11--0.45 & 3.00 & 83 & 80 \\
GR00T & Batteries & 45 & 360 & 0.219 & 0.234 & 0.12--0.34 & 2.64 & 136 & 91 \\
GR00T & Scissors & 34 & 248 & 0.113 & 0.120 & 0.00--0.24 & 1.75 & 141 & 125 \\
GR00T & Towels & 43 & 296 & 0.389 & 0.096 & 0.01--0.17 & 1.56 & 189 & 132 \\
GR00T & Spoons & 42 & 336 & 0.280 & 0.336 & 0.15--0.50 & 3.35 & 100 & 72 \\
OpenPI & Batteries & 43 & 344 & 0.189 & 0.212 & 0.09--0.32 & 2.48 & 139 & 97 \\
OpenPI & Scissors & 35 & 276 & 0.170 & 0.203 & 0.02--0.36 & 2.40 & 115 & 99 \\
OpenPI & Towels & 42 & 304 & 0.398 & 0.168 & 0.08--0.25 & 2.04 & 149 & 106 \\
OpenPI & Spoons & 43 & 344 & 0.404 & 0.273 & 0.13--0.41 & 2.91 & 118 & 82 \\
SmolVLA & Batteries & 34 & 272 & 0.029 & 0.123 & 0.00--0.23 & 1.86 & 146 & 129 \\
SmolVLA & Scissors & 26 & 192 & 0.052 & 0.093 & 0.00--0.18 & 1.59 & 121 & 139 \\
SmolVLA & Towels & 27 & 156 & 0.045 & 0.128 & 0.04--0.21 & 1.61 & 97 & 107 \\
SmolVLA & Spoons & 29 & 232 & 0.134 & 0.291 & 0.16--0.41 & 3.04 & 76 & 79 \\
\end{longtable}

Two descriptive patterns, one of which survives scrutiny.

\emph{Objects, not policies, order the cells.} In the mixed cohort the four Wooden-spoons cells occupy the top four
ranks (0.273, 0.336, 0.285, 0.291) and Towels has the lowest object mean, 0.124, against Spoons 0.297, Batteries 0.203
and Scissors 0.172 (§4.1 above). The bottom four \emph{cells} are not all Towels, though: three of them are
(GR00T-Towels 0.096, ACT-Towels 0.103, SmolVLA-Towels 0.128) and the fourth is SmolVLA-Scissors at 0.093, the minimum of
the table, with GR00T-Scissors 0.120 just above it. Object means and cell extremes are two different statements and only
the first is what the ranking supports. Policy means span 0.16--0.23 and are not ordered by competence: SmolVLA is the
weakest policy overall yet contributes the second-highest single cell. The clustering is a property of what the task
demands --- pulling a folded towel out of a tote is a different manipulation from extracting a pair of scissors ---
rather than of how good the policy is. The practical consequence: budgets should be set per object, not per benchmark.

\emph{But the object ordering is not stable.} Restricting to the 399 manually reviewed episodes reverses it: Spoons
falls to 0.135 and Batteries rises to 0.215 (median \(\rho\) 0.118, mean 0.141 against 0.207/0.198 in the mixed cohort),
with four cells moving by 0.19--0.22. Manual review is applied to the messy episodes --- partial successes, drops, edge
cases --- so the restricted cohort is a different difficulty mix, not a random subset. With 26--47 episodes per cell and
95\% intervals about 0.2 wide, neither ordering is established. We report both and treat the object ordering as a
description of this cohort.

\textbf{The ordering is unstable, but a budget does not need it to be.} Three facts pin the decision. The per-object
\(\rho\) differs across cohorts by up to 0.16 (spoons 0.297 mixed against 0.135 reviewed; batteries 0.203 against 0.215
in the other direction). Each cell's 95\% interval is about 0.2 wide, which is wider than that shift for three of the
four objects. And the two errors are not symmetric: over-budgeting costs episodes, under-budgeting costs a confident
ranking that the data cannot support. The clause that follows is therefore not ``budget per object'' but ``budget per
object \(\times\) cohort, designed on the upper end of the interval'': use \(\rho_{\text{hi}}\), the upper 95\% bound,
taking the larger cohort's bound when the two disagree. That is the trial literature's own practice --- design effects
should be built on a conservative ICC estimate rather than the point value \cite{donner2000,campbell2000} --- applied to a quantity that
happens to be unstable.

Table 2 gives the numbers. Spoons is the case that matters: its bill is 529 episodes on the point estimate and 686 on
the bound, and the reviewed cohort's bound (0.236) sits comfortably inside the mixed cohort's (0.443), so the bound
survives the cohort flip that the point estimate does not. Batteries is the only object where review makes the number
worse: its reviewed bound is 0.363 against the mixed 0.324, so the design bound moves up rather than down. A budget
quoted as ``spoons: 529 episodes'' invites the reader to treat a within-cohort point estimate as a fact about the
object; ``spoons: 530--690, designed on \(\rho \le 0.44\)'' does not, and it is the form the reporting standard asks
for.

\needspace{12\baselineskip}
\textbf{Table 2.} Per-object ICC in the two cohorts, and the episode bill at \(\delta = 5\) pp, \(\alpha = 0.05\), 80\%
power. Object \(\hat\rho\) is the mean of the four cells on Fisher's \(z\) scale, back-transformed; the bracket
(labelled env., for envelope) is the mean of the four cell bounds --- a conservative envelope, not a confidence interval
for the object mean. Bills are medians over the four policies in that object; the \texttt{bound} column designs on
\(\rho_{\text{hi}}\), the larger of the two cohorts' object-level 95\% upper bounds. This is an object-level program;
the per-cell program behind §6's 419/737 uses the cell-level bounds of Table 1 and is a different calculation.
\nopagebreak[4]

\begin{longtable}[]{@{}llllll@{}}
\toprule\noalign{}
Object & ρ̂ mixed (env.) & ρ̂ reviewed (env.) & ρ design & episodes at ρ̂ & at bound \\
\midrule\noalign{}
\endhead
\bottomrule\noalign{}
\endlastfoot
Spoons & 0.297 {[}0.14, 0.44{]} & 0.135 {[}0.03, 0.24{]} & 0.443 & 529 & 686 \\
Scissors & 0.172 {[}0.05, 0.29{]} & 0.115 {[}0.02, 0.23{]} & 0.287 & 210 & 288 \\
Towels & 0.124 {[}0.03, 0.21{]} & 0.103 {[}0.01, 0.20{]} & 0.206 & 327 & 447 \\
Batteries & 0.203 {[}0.08, 0.32{]} & 0.215 {[}0.07, 0.36{]} & 0.363 & 303 & 415 \\
\end{longtable}

What is stable across cohorts is the magnitude: every cell in both cohorts has positive within-episode correlation, the
median is 0.12--0.21, the design effect is 1.5--3.4, and no cell behaves like independent draws.

\subsection{4.2 Saturation, and what an episode is worth}\label{saturation-and-what-an-episode-is-worth}

As \(J\) grows, \(n_{\text{eff}} = J/(1+(J-1)\rho)\) rises and then flattens, with the ceiling \(1/\rho\) set by the
correlation and not by the budget. At \(\rho = 0.20\) the ceiling is five independent operations per episode, whether
the episode scores 8 items or 80; at the observed \(J = 8\) the curve is already at 3.3 of its asymptote 5.0.

The ceiling is a statement about a fixed-length episode, not about the best design. If an episode costs \(c_1\) per
scored item plus a reset cost \(c_0\) that does not scale with \(J\), the information per unit cost is

\[\frac{n_{\text{eff}}(J)}{c_0 + c_1 J} = \frac{1}{1+(J-1)\rho}\cdot\frac{J}{c_0 + c_1 J},\]

which is maximised at \(J^{*} = \sqrt{(c_0/c_1)(1-\rho)/\rho}\). At \(\rho = 0.2\) and \(c_0/c_1 = 4\) this is
\(J^{*} = 4\): four items per episode, with a shorter episode and a second reset, delivers the same information for
about 11\% less wall clock than eight items in one. The rule is a design statement, and it is testable in any benchmark
that logs both the reset and the per-item time; PhAIL logs the per-item timestamps but not the reset, so the ratio is an
assumption here and should be measured before it is acted on.

\begin{figure}[H]
\centering
\includegraphics[width=0.62\textwidth]{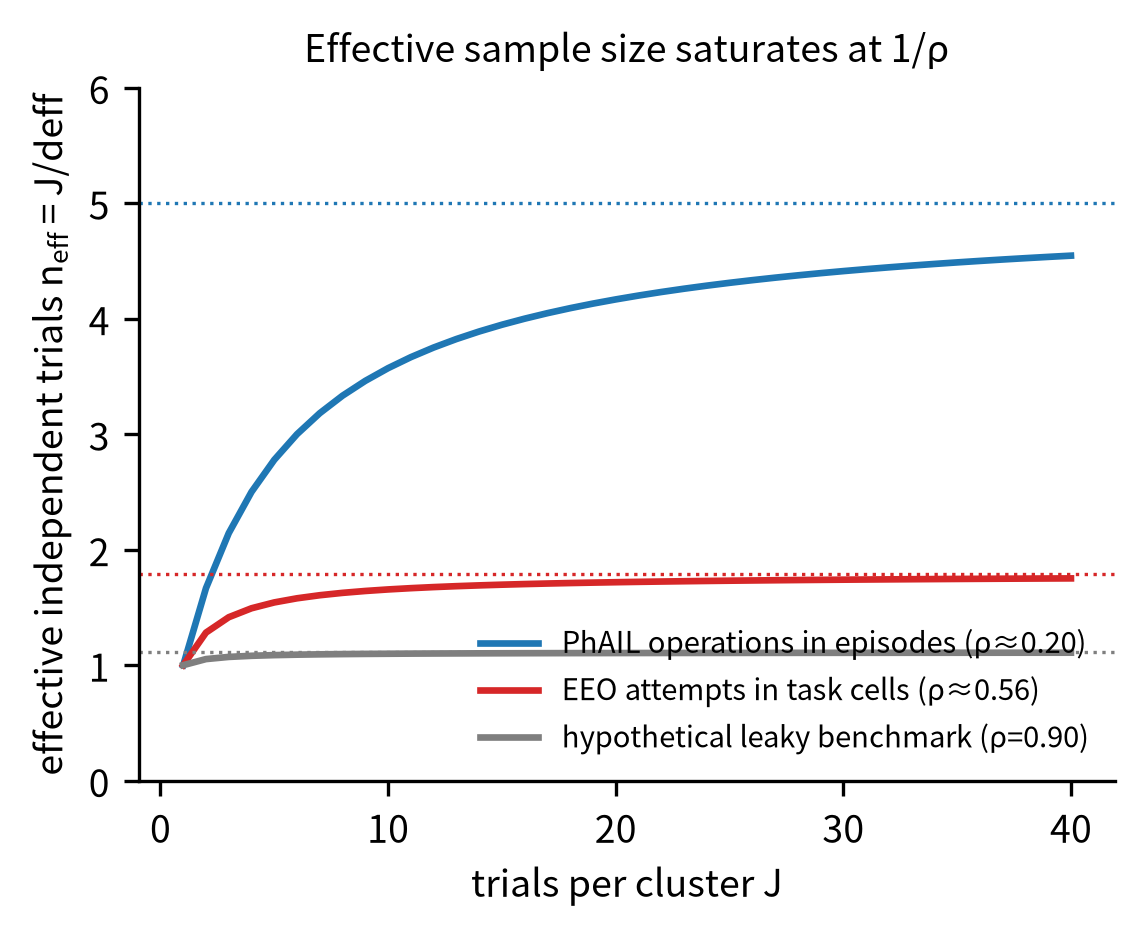}
\caption{Effective sample size per cluster against trials per cluster, for three readings of the same PhAIL episodes
(the cell-level reading is in Table 3). Dotted lines: the asymptote 1/ρ.}
\end{figure}

\needspace{14\baselineskip}
\subsection{4.3 Four readings of the same episodes}\label{four-readings-of-the-same-episodes}

\textbf{Table 3.} Four intraclass correlations from the same 594 episodes, and what each design effect implies. The
first row is PhAIL's own appendix H; the rest are measured here.
\nopagebreak[4]

\begin{longtable}[]{@{}lcccccl@{}}
\toprule\noalign{}
Reading & Trial unit & Cluster & ρ(60 s) & deff@J=8 & 1/ρ & Buys \\
\midrule\noalign{}
\endhead
\bottomrule\noalign{}
\endlastfoot
Raw interval time (app. H) & interval & episode & 0.66--0.71 & 5.6--6.0 & 1.4--1.5 & episode pace \\
Interval binary & interval & episode & 0.284 & 3.0 & 3.5 & speed at τ \\
Item binary & item & episode & 0.198 & 2.4 & 5.0 & order completion \\
Item binary, cell cluster & item & cell & 0.080 & 1.6 & 12.5 & task average \\
\end{longtable}

The four numbers are all correct, and they differ by a factor of eight. Raw interval time is the most clustered because
episodes differ in pace and a slow episode is slow throughout; thresholding at \(\tau\) removes much of that spread;
averaging over eight items per episode removes more; and making cells the clusters replaces the within-episode question
with a between-cell one, where the variance is the leaderboard signal. The design effects at \(J = 20\) are 13.5--14.5,
6.4, 4.8 and 2.5 respectively; at the observed \(J = 8\) they are 5.6--6.0, 3.0, 2.4 and 1.6.

This is the paper's central practical claim: \textbf{the design effect must be quoted with its triple}, and a
benchmark's aggregate calibration does not transfer across estimands. PhAIL's \(D \approx 2.25\) is calibrated for the
KS statistic on the interval clock; our 2.39 is the binary item-clock value at \(J = 8\). They are different statistics
on different clocks, so the 6\% closeness is convergent validity and not identity --- two independent routes landing in
the same neighbourhood, neither of them transferable. What does transfer is the direction of the error when a number is
borrowed across estimands: 2.25 understates the interval-clock clustering by a factor of 1.3 at \(J = 8\) and 2.8 at
\(J = 20\).

\textbf{The promise in §3.3, run as a test.} Section 3.3 predicted that the size-weighted and equal-weighted analyses of
a cell would separate on the clock whose cluster size is informative, and agree on the clock whose size is exogenous.
Table 4 reports both analyses for both clocks, averaged over the 16 cells. On the item clock the two agree to three
decimals: 0.198 size-weighted (one-way ANOVA, equivalently a size-weighted estimating equation) against 0.196 from
equal-weighted cluster means, a mean absolute shift of 0.006 and a largest cell shift of 0.046. On the interval clock
they do not: 0.284 against 0.206, a mean absolute shift of 0.096, a largest cell shift of 0.240 (SmolVLA on Scissors;
the next-largest is 0.215, SmolVLA on Towels), and a relative gap of 38\%. The direction is the one the size--outcome
association predicts --- equal weighting puts more weight on the small episodes, which within a cell are slightly less
likely to succeed (mean within-cell Spearman between interval count and success \(+0.13\)) --- and it is the separation
the trial literature predicts for informative size \cite{kahan2023,kahan2024,blette2026}.

\textbf{Table 4.} The two analyses of each clock, averaged over the 16 cells. Size-weighted = one-way ANOVA ICC(1) with
\(n_0\) (the quantity printed in Table 1); equal-weighted = the same variance decomposition applied to cluster means
with every episode counted once. \(n_{\text{eff}}\) for a nominal 30-episode cell at \(J = 8\).

\begin{longtable}[]{@{}lllllll@{}}
\toprule\noalign{}
Clock & ρ size-weighted & ρ equal-weighted & mean \(\Delta\) & max \(\Delta\) & deff (J=8) & n\_eff, 30-ep \\
\midrule\noalign{}
\endhead
\bottomrule\noalign{}
\endlastfoot
Item clock & 0.198 & 0.196 & 0.006 & 0.046 & 2.39 / 2.37 & 100 / 101 \\
Interval clock & 0.284 & 0.206 & 0.096 & 0.240 & 2.99 / 2.44 & 80 / 98 \\
\end{longtable}

One bookkeeping detail keeps the 0.206 honest. One interval-clock cell (SmolVLA on Towels, 18 clusters of at least two
intervals) returns a negative between-cluster component (\(-0.006\)) and is truncated at zero rather than reported as a
negative correlation; that is the standard convention for a variance decomposition, and dropping the cell instead of
truncating it moves the equal-weighted mean from 0.206 to 0.220 and the separation from 0.096 to 0.088.

Which of the two is right depends on the question, and this paper's question is the per-cell rate: an equal-weighted
analysis of cluster means estimates what the average \emph{episode} does, a size-weighted one what the average
\emph{operation} does, and a per-cell rate is the second. The practical consequence is directional and small in one
case, large in the other. For the interval clock the size-weighted value (0.284) is the larger of the two, so a budget
built on it errs toward more episodes; the ``interval clock detects less'' argument in this section is also made with
the larger value, so it is conservative in the same way. A table that instead reported the equal-weighted 0.206 would
carry deff 2.44 instead of 2.99 and claim about a quarter more precision for the per-cell estimand than that estimand
licenses.

\begin{figure}[H]
\centering
\includegraphics[width=0.78\textwidth]{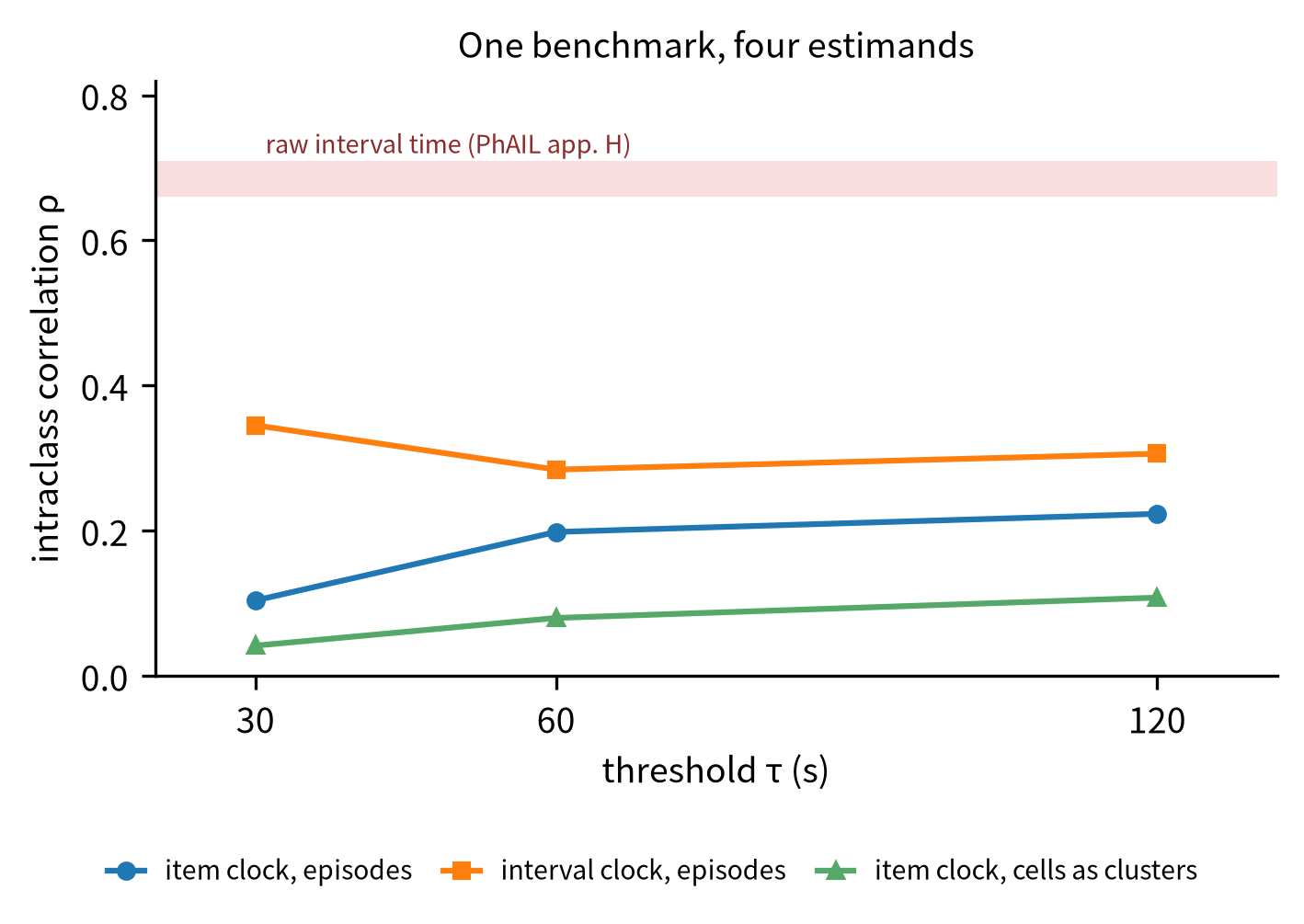}
\caption{Intraclass correlation by threshold for the four readings. The interval clock runs about 1.4× the item clock at
τ ≥ 60 s, and 3.3× at τ = 30 s where the item clock collapses; the cross-cell reading is an order of magnitude smaller.}
\end{figure}

The clock also changes what a budget buys, and not only through \(\rho\). Table 5 compares the two binary clocks at
\(N = 30\) episodes per cell.

\needspace{12\baselineskip}
\textbf{Table 5.} Detection rate at \(N = 30\) episodes per cell, by pair and clock; \texttt{item}/\texttt{int.} at
\(\tau = 30\), 60, 120 s; last column macro-KS (§3.4). Provenance is mixed by column and printed rather than smoothed:
item and interval columns from the clock run (\texttt{discernibility\_clock.csv}, 200 outer trials), the KS column from
the \(B = 999\) rerun (\texttt{discernibility\_b999.csv}, 100 trials), a different draw; rows are not paired, and Table
6 is the internally consistent version.
\nopagebreak[4]

\begin{longtable}[]{@{}llllllll@{}}
\toprule\noalign{}
Pair & item 30 s & item 60 s & item 120 s & int. 30 s & int. 60 s & int. 120 s & KS \\
\midrule\noalign{}
\endhead
\bottomrule\noalign{}
\endlastfoot
OpenPI vs GR00T & 0.22 & 0.20 & 0.07 & 0.16 & 0.11 & 0.12 & 0.29 \\
OpenPI vs ACT & 0.07 & 0.17 & 0.29 & 0.12 & 0.17 & 0.20 & 0.48 \\
OpenPI vs SmolVLA & 1.00 & 1.00 & 1.00 & 0.78 & 0.92 & 0.86 & 0.97 \\
GR00T vs ACT & 0.34 & 0.01 & 0.06 & 0.25 & 0.17 & 0.15 & 0.49 \\
GR00T vs SmolVLA & 0.99 & 1.00 & 1.00 & 0.57 & 0.88 & 0.81 & 0.98 \\
ACT vs SmolVLA & 1.00 & 1.00 & 1.00 & 0.84 & 0.77 & 0.69 & 0.85 \\
\end{longtable}

The interval clock has about 1.4× the correlation at \(\tau \ge 60\) s and 3.3× at \(\tau = 30\) s (0.345 against
0.104), where the item clock collapses towards the floor, and it carries a much higher base rate (0.66 against 0.21 at
\(\tau = 60\) s), and it detects fewer pairs at every budget: 0.45/0.50/0.47 against 0.61/0.56/0.57 for the item clock
at \(\tau = 30/60/120\) s. Its per-operation information is genuinely lower --- a policy that places three items quickly
and then stalls produces a long list of fast intervals, which is why the interval clock is a \emph{speed} metric and not
a completion metric. The practical reading is not that one clock is wrong; it is that a benchmark quoting ``operations''
must say which clock it counted, because the two clocks buy different amounts of evidence from the same episodes. Which
clock a reader should use is therefore a question about the statistic, not a preference, and PhAIL's own public
definition settles which clock its statistic is on: the About page defines pick-and-place Reliability as ``Percent of
items placed, each within 120 s of the previous item'' \cite{phail2026about} --- an inter-operation interval, at the 120 s horizon
its efficiency experiment uses. On that clock the binary correlation is \(\rho = 0.306\) at \(\tau = 120\) s,
i.e.~\(\mathrm{deff} = 3.14\) at a nominal \(J = 8\), and 0.284 at \(\tau = 60\) s (\(\mathrm{deff} = 2.99\)); the
item-clock figures (0.198 and 2.39 at 60 s) are kept only for what a per-cell success rate is worth. Neither pair
corrects the other; a table that prints one without saying which is the ambiguity this paper is about.

\textbf{The two clocks do not stand on the same footing, and this is the condition the trial literature names.} The item
clock's cluster size is set by protocol: an episode scores four to eight items, truncation at \(\tau\) only shortens the
list, and the observed mean is 7.5 with 87\% of episodes at the ceiling. Within cells, size and outcome are unassociated
there --- the Spearman coefficient averages \(+0.03\) and runs \(-0.26\) to \(+0.23\) across eight cells that contain
both values, with none reaching \(p < 0.05\). The interval clock's cluster size is an outcome: every placement emits an
interval, an item that is never placed emits none, and a Safety episode adds a ghost. At the corpus level the
consequence is visible --- successful episodes carry 8.3 intervals against 5.6 for failures --- which is informative
cluster size in its plainest form, and the condition under which the two analyses of Table 4 separate \cite{kahan2023,kahan2024}. Within
cells the size--outcome association is weak but positive (mean \(+0.13\), range \(-0.06\) to \(+0.29\), none at
\(p < 0.10\)), which is enough to produce the 0.096 mean separation and not enough to make the separation unstable.

The reading for this paper is therefore specific rather than apologetic. The interval clock's 0.284 is the
size-weighted, participant-average value, which is the quantity a per-cell rate wants; the equal-weighted 0.206
describes the average episode rather than the average operation and is not what Table 1's per-cell columns claim. The
gap between them is the price of the estimand, and it is bounded above by the larger value: budgets and power statements
built on 0.284 over-provision rather than under-provision, and the claim that the interval clock detects less (§4.5) is
made at the same conservative end. What would be wrong is the reverse: an interval-clock table reporting 0.206 would
claim deff 2.44 where the per-cell estimand carries 2.99, and with it about a quarter more precision than it has.

\subsection{4.4 What thirty episodes buy, in three readings}\label{what-thirty-episodes-buy-in-three-readings}

A common shorthand is that 30 rollouts per cell, each with eight items, are worth about 1.7--1.9 independent samples ---
the figure a pooled design effect from a heterogeneous archive implies. Three readings of the same cell show what that
shorthand conflates:

\begin{itemize}
\tightlist
\item
  \textbf{Operation units, per cell.} \(30 \times 7.5 = 225\) operations, \(\mathrm{deff} = 2.39\),
  \(n_{\text{eff}} \approx 94\) independent operations (72--139 across cells).
\item
  \textbf{Episode units, per cell.} \(225/2.39/7.5 \approx 12.5\) effective episodes: a 30-episode cell carries the
  precision of 12--13 episodes (9--20 across cells).
\item
  \textbf{Cross-cell reading.} If the estimand is a model's average over tasks and cells are the clusters
  (\(\rho = 0.080\) at \(\tau = 60\) s), then one cell's 20 attempts are worth \(20/(1+19\times0.080) \approx 7.9\)
  \emph{attempt-equivalents} --- that is \(7.9/20 \approx 0.40\) of one cell, because all 20 attempts sit inside a
  single cluster. Twenty attempts inside one cell buy almost nothing about the population of cells, and what they do buy
  is bought by sampling more cells, not more attempts.
\end{itemize}

The 1.7 figure belongs to none of these. It comes from a pooled estimator over heterogeneous (model, task, scene) cells
in another archive, where the between-cell spread is large relative to within-cell variation. Inside PhAIL the same
pooled calculation gives 0.080 --- a factor of seven lower --- which is the cleanest available demonstration that a
pooled ICC over heterogeneous cells is a statement about the cell population, not about the attempts.

The honest headline, for any benchmark of this shape and PhAIL as the instance we can check: \textbf{a 30-episode cell
reports 225--240 operations and carries the statistical information of about 12--13 episodes} --- a factor of 2.3, not
of 17. The factor belongs to clustered per-cell rates; what PhAIL contributes is the artifact that lets it be computed
rather than guessed.

\subsection{4.5 Discernibility: a partial, calibrated
reproduction}\label{discernibility-a-partial-calibrated-reproduction}

\begin{figure}[H]
\centering
\includegraphics[width=0.92\textwidth]{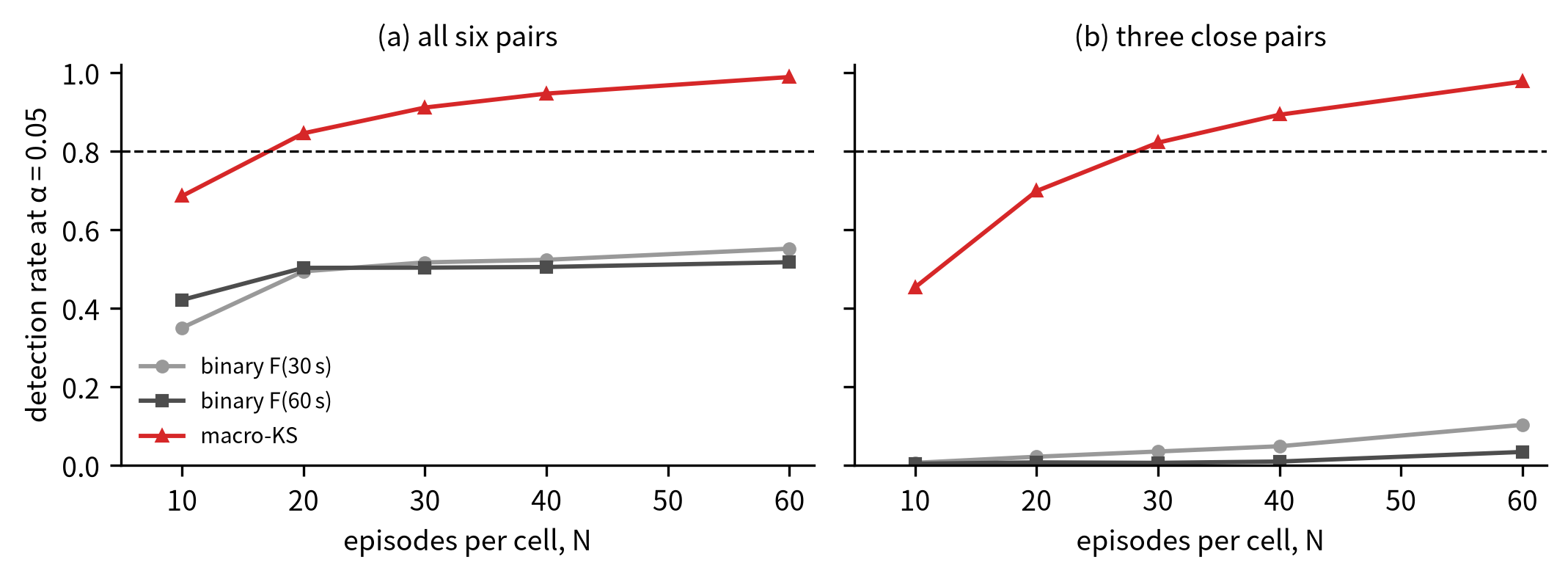}
\caption{Detection rate against episodes per cell at τ = 120 s. (a) mean over all six model pairs; (b) the three close
pairs. All four curves are drawn from the same B = 999 rerun (100 outer trials, \texttt{discernibility\_b999.csv}), so
the item-clock curves here are the matched-draw versions and differ from Table 5's clock run by up to two points at N =
30. Binary tests use the design-effect corrected variance; macro-KS uses per-object KM distances over inter-operation
times with a pooled-resample permutation p-value at B = 999.}
\end{figure}

At \(N = 30\) episodes per cell, averaged over the six pairs, our pipeline detects 0.61 of comparisons with the item
clock at \(\tau = 30\) s, 0.56 at 60 s, 0.57 at 120 s, and 0.68 with macro-KS. The published figures are 0.55, 0.66 and
0.90, and they are not three points on one curve: 0.55 and 0.66 are threshold comparisons at two thresholds, while 0.90
is the distributional statistic. The like-for-like contrasts are therefore three, not one:

\begin{itemize}
\tightlist
\item
  item clock at 30 s: \textbf{0.61 against 0.55} --- replicates;
\item
  item clock at 60 s: \textbf{0.56 against 0.66} --- ten points low;
\item
  macro-KS: \textbf{0.68 against 0.90} --- twenty-two points low.
\end{itemize}

Our item clock is also nearly flat in \(\tau\) (0.61, 0.56, 0.57) where the published binary rises eleven points between
its two thresholds. A threshold on a fraction of scored items has no knob that lengthens with \(\tau\), and a KM
distance over intervals does. That flatness is a property of our statistic, and it is why the three contrasts above ---
not a single ratio of curves --- are the only honest way to state the difference.

The ordering still replicates where it matters --- at \(N = 30\) macro-KS separates the three close pairs at 0.42
against 0.18 for the item clock --- but the level does not. What the six-pair average hides is a \emph{distance}
interaction, and it is more useful than any crossing point. Split the pairs by how far apart the two policies are (Table
6).

\needspace{12\baselineskip}
\textbf{Table 6.} Detection rate at five budgets, split by distance, all columns from the same \(B = 999\) rerun
(\texttt{discernibility\_b999.csv}, 100 outer trials per point) so that the two statistics are measured on identical
draws. Close pairs are the three pairings among OpenPI, GR00T and ACT; far pairs are the three pairings with SmolVLA.
The binary column is the item clock at \(\tau = 30\) s; macro-KS is the sup-distance between per-object Kaplan--Meier
curves of inter-operation times on the 0--240 s grid (the statistic of Figure 4, and the interval clock of §3.4), so the
two columns differ in threshold as well as in form; §4.5 prints the matched-\(\tau\) version.
\nopagebreak[4]

\begin{longtable}[]{@{}lllll@{}}
\toprule\noalign{}
Episodes per cell & close: bin. & close: KS & far: bin. & far: KS \\
\midrule\noalign{}
\endhead
\bottomrule\noalign{}
\endlastfoot
10 & 0.10 & 0.14 & 0.95 & 0.61 \\
20 & 0.15 & 0.24 & 0.99 & 0.82 \\
30 & 0.18 & 0.42 & 1.00 & 0.93 \\
40 & 0.30 & 0.54 & 1.00 & 0.99 \\
60 & 0.31 & 0.75 & 1.00 & 1.00 \\
\end{longtable}

On the three close pairs macro-KS is ahead at every budget --- 0.14 against 0.10 at \(N = 10\), 0.42 against 0.18 at
\(N = 30\), 0.75 against 0.31 at \(N = 60\). On the three far pairs the binary threshold saturates almost immediately
(0.95 at \(N = 10\), 0.99 at \(N = 20\)) while macro-KS needs more than thirty episodes to reach 0.93. The pool
therefore averages two different regimes: a test doing real work, and a test separating policies that no reader needed a
test to separate.

\textbf{Matching the clock widens the gap rather than closing it.} The two columns of Table 6 share their draws but not
their \(\tau\): the binary is read at 30 s, the KS integrates the whole 0--240 s grid. The same rerun carries the item
clock at 60 and 120 s, so the comparison can be made at the grid's own horizon. On close pairs at \(N = 30\), 40 and 60
the binary reads 0.13, 0.20 and 0.28 at \(\tau = 120\) s --- three to ten points \emph{below} its 30 s values ---
against 0.42, 0.54 and 0.75 for the KS. On far pairs the 120 s binary saturates earlier still (1.00 from \(N = 10\)).
Raising the threshold does not buy the binary power on this surface: at 120 s the item clock has moved toward its
ceiling (mean per-cell rate 0.27 against 0.14 at 30 s), and the absolute gap between two policies narrows as both arms
complete more of the order. That is the clock difference of §4.3 appearing as power instead of as \(\rho\), and it is
why Table 6 keeps the 30 s column --- the more favourable of the two for the threshold test.

That also explains why the pooled average crosses, and why the crossing should not be the headline. It falls between
\(N = 20\) (0.53 for KS against 0.57 for the binary) and \(N = 30\) (0.68 against 0.59), about three-tenths of the way
(the gap is \(0.04\) below and \(0.09\) above), i.e.~near 23 --- and on a budget grid of five points ``between 20 and
30'' is the resolution we can defend. Below that, and especially on the far pairs, two things happen at once: with fewer
than about ten events per arm the permutation distribution of \(\sup_t|F_a - F_b|\) cannot resolve a small distance, and
the pooled resample widens the null furthest where the arms are least alike, so a distributional test has to clear a
null it has made wide itself while a binomial threshold pays nothing for the same separation.

The binary figures in this paragraph and in Table 6 come from the same rerun draw as the KS column
(\texttt{discernibility\_b999.csv}); Table 5 reports an independent clock run of the same statistic, whose \(N = 30\)
item rate is 0.61 rather than 0.59. The two draws differ by two points and should not be mixed inside one comparison.

Three candidate explanations, separated:

\begin{itemize}
\tightlist
\item
  \textbf{Variance handling.} Testing the same drawn episodes with the analytic design-effect variance and with a
  pooled-resample cluster bootstrap gives 0.580 against 0.578 at \(\tau = 60\) s (mean over the six pairs), a difference
  under one percentage point. The variance correction is not the gap.
\item
  \textbf{What the metric is computed on.} Our item clock is a fraction of scored items; the published \(F\) is a KM
  curve over inter-operation intervals. The two have different denominators, censoring conventions and per-cell levels
  (0.03--0.40 against 0.18--0.67). A threshold statistic's power depends on where the threshold sits relative to the
  level, so a 10-point difference in level moves detection substantially; §4.3 shows the interval clock is the
  lower-power of the two in our hands, consistent with the published pipeline needing a distributional statistic to
  recover resolution.
\item
  \textbf{Resolution of the \(p\)-value.} With \(B = 50\) and \(p = (1+\#)/(B+1)\) \cite{phipson2010}, \(p < 0.05\) requires
  \(\# \le 1\), so under a uniform null the test rejects at most \(2/51 = 0.039\) of the time: the first-pass Type-I
  column was capped below \(\alpha\) by the grid, not calibrated by the construction, and the same grid cannot separate
  0.048 from 0.052. At \(B = 999\) the cap moves to \(49/1000 \approx 0.049\) and the same null rejects 0.055, 0.055,
  0.050 and 0.075 for OpenPI, GR00T, ACT and SmolVLA (mean 0.059, Table 7); detection rises with it, from 0.63 to 0.68
  at \(N = 30\) and from 0.82 to 0.87 at \(N = 60\). A \(p\)-grid of 0.02 is too coarse to argue about a 5\% level, and
  the movement it produced was in the direction the grid predicts, not a puzzling one ---
  \texttt{analysis/ks\_resolution.py} reproduces both runs and is the reason this bullet exists. This is a silent instrument error of the statistical kind, in Liu's sense \cite{liu2026silent}:
  the grid produces a number that reads as conservatism and hides the mechanism that capped it,
  and the fix is the same shape --- print the quantity that exposes the mechanism, here
  \texttt{resolution\_min} and \texttt{attainable\_max}.
\item
  \textbf{The level that remains.} With the grid removed, our null and PhAIL's are calibrated to the same order (0.059
  against their 0.060), so null construction no longer explains 0.68 against 0.90. Their figure is not a grid artefact
  either: with \(B = 500\) --- the replication count stated in appendix J of \cite{phail2026} --- and \(p = (1+\#)/(B+1)\), the two quantities that ERS-6 keeps apart both matter here --- the
  grid's step is \(\mathrm{resolution\_min} = 1/501 \approx 0.002\), and the largest \(p\) it can print below
  \(\alpha = 0.05\) is \(\mathrm{attainable\_max} = 25/501 \approx 0.0499\), which is also the most an exactly
  exchangeable null can reject. The published 0.060 sits above that ceiling, and \(\mathrm{resolution\_min}\) and \(\mathrm{attainable\_max}\) follow from that \(B\) by arithmetic, so the excess is a property of the pooled-resample null rather than of the grid --- a deduction from their stated \(B\), not a quotation of their conclusion. What remains is the statistic's definition and where its level sits: our per-cell levels run
  0.03--0.40, theirs 0.18--0.67, and a distance statistic's sensitivity depends on where the two curves sit. 0.90 and
  0.68 are therefore each the level that its own statistic reaches under its own analysis; they measure the same pair of
  policies with different statistics and different nulls, and neither figure is a correction of the other.
\end{itemize}

The honest reading is \emph{partial reproduction} on levels and \emph{full reproduction} on the claim that matters:
distributional tests resolve close pairs that threshold tests cannot, at every budget we tested, while the absolute
levels do not replicate. A benchmark choosing between the two statistics should take the ordering, not the level.

\textbf{The rule this supports is conditional, and weaker than ``KS from 20 episodes up''.} Table 6 gives a lookup, and
it also gives the ceiling: on close pairs macro-KS is ahead of the threshold at every budget tested, but on the same
pairs it never reaches 80\% within the \(N \le 60\) range we can run --- 0.14, 0.24, 0.42, 0.54, 0.75. So the published
close-pair \(N_{0.8} \le 30\) does not reproduce at any budget we tested, and what reproduces is the ordering. The
honest clause is therefore: ``we compared two policies expected to differ by a few points at \(N = 30\) episodes per
cell with macro-KS, which detects 0.42 of such pairs where a binary threshold detects 0.18; neither statistic reaches
80\% inside 60 episodes per cell, so this comparison is underpowered for a confident ranking and is reported with
intervals.'' For a \emph{large} pair the binary threshold saturates by \(N = 20\) and the distributional statistic only
adds cost. That is more useful than ``use KS, not a threshold'', which is false on half of the surface Table 6 covers
and optimistic on the other half.

\textbf{Is the pipeline correctly sized?} Table 7 reports the same-model split. For the item clock the empirical
rejection rate at \(\alpha = 0.05\) runs 0.040--0.070 (mean 0.051, Table 7) --- correctly calibrated, and the
design-effect variance is the reason. For macro-KS with the permutation \(p\)-value it is 0.050--0.075 (mean 0.059) at
\(B = 999\), against 0.01--0.10 at \(B = 50\), where 0.039 was the ceiling.

\needspace{12\baselineskip}
\textbf{Table 7.} Empirical Type-I error at \(\alpha = 0.05\) under a same-model split (both arms from the same policy;
400 splits per cell for the binary rows, 200 for the KS rows).
\nopagebreak[4]

\begin{longtable}[]{@{}lllll@{}}
\toprule\noalign{}
Test & OpenPI & GR00T & ACT & SmolVLA \\
\midrule\noalign{}
\endhead
\bottomrule\noalign{}
\endlastfoot
binary F(30s) & 0.050 & 0.042 & 0.050 & 0.040 \\
binary F(60s) & 0.058 & 0.050 & 0.065 & 0.048 \\
binary F(120s) & 0.050 & 0.070 & 0.048 & 0.045 \\
macro-KS (perm \(p\), \(B=50\)) & 0.030 & 0.010 & 0.060 & 0.100 \\
macro-KS (perm \(p\), \(B=999\)) & 0.055 & 0.055 & 0.050 & 0.075 \\
nominal & 0.050 & 0.050 & 0.050 & 0.050 \\
\end{longtable}

The asymmetry matters for how the KS result should be read. \(\mathrm{deff}\) is exact for a mean; \(\sup_t|F_a-F_b|\)
is not a mean, and an effective-\(n\) substitution has no theoretical warrant for it. We tried it first: an asymptotic
\(p\)-value on a deff-corrected effective \(n\) over-rejects its own null badly where events are sparse --- a same-model
split gave 0.07, 0.12, 0.20 and 0.99 rejection for OpenPI, GR00T, ACT and SmolVLA --- and its detection rates (0.9+) are
an artifact of that inflation, not evidence of power. The permutation \(p\)-value in Table 7 fixes the size
(0.050--0.075 at \(B = 999\)) and costs the level: 0.68 instead of 0.90 at \(N = 30\). Of the 0.27 gap at \(B = 50\), roughly 0.05 was measurement --- the grid capped Type-I and suppressed detection --- and the remaining 0.22 is the statistic's level and definition. PhAIL's appendix J is the confirmation that the calibration question can be answered on either side: its own
three null setups reject at a mean of 0.060 against \(\alpha = 0.05\), ours at 0.059, so both pipelines are mildly
anti-conservative in the same direction and by the same amount. This extends PhAIL's calibration rather than
contradicting it, and it locates the 0.22 in the statistics rather than in their nulls: 0.90 is the level the published
statistic attains under its own analysis, 0.68 the level ours attains under a calibrated permutation null, and the two
are reported here as measured rather than as rival estimates of one quantity.

\subsection{4.6 The budget rule, with the inputs printed}\label{the-budget-rule-with-the-inputs-printed}

Every quantity in §3.5 is a column of Table 8, so the arithmetic can be checked cell by cell. At \(\delta = 5\)
percentage points, \(\alpha = 0.05\) two-sided, 80\% power and the \(\tau = 60\) s per-cell \(p\) and \(\rho\): median
\textbf{311 episodes per cell}, range 42--550. Treating operations as independent gives a median of 127, so the design
effect roughly doubles the bill.

Two features of that range invite misreading.

\begin{itemize}
\tightlist
\item
  The low end (42) is one cell, SmolVLA on Batteries, where \(p = 0.03\): a 5-point absolute difference at a 3\% base
  rate is a large relative effect, so the cell needs few episodes. Budgets computed at \(p \approx 0.35\) alone cannot
  reach it. A reader recomputing with \(p \in [0.29, 0.41]\) will obtain 280--640; the discrepancy is the \(p\) range,
  not the formula.
\item
  The high end (530--550) is the three cells with both a high completion rate and a high ICC (Spoons, 0.273--0.336),
  where the two penalties compound.
\end{itemize}

Across the 16 cells the base rate does most of the work: \(p(1-p)\) spans a factor of 8.55 (0.028 to 0.241) while
\(\mathrm{deff}/J\) spans 1.94 (0.216 to 0.419). The 13-fold spread in the episode bill is therefore mostly a base-rate
spread, and a budget quoted for one \(p\) is not a benchmark-wide budget.

\needspace{12\baselineskip}
\textbf{Table 8.} Episode budget at \(\tau = 60\) s, \(\delta = 5\) pp, 80\% power, with every input exposed.
\(n_{\text{ops}}\) is per arm; \texttt{episodes} is \(n_{\text{ops}}\,\mathrm{deff}/J\).
\nopagebreak[4]

\begin{longtable}[]{@{}llllllll@{}}
\toprule\noalign{}
Model & Object & p & ρ & J & deff & n\_ops per arm & episodes \\
\midrule\noalign{}
\endhead
\bottomrule\noalign{}
\endlastfoot
ACT & Batteries & 0.177 & 0.241 & 8.0 & 2.69 & 915 & 308 \\
ACT & Scissors & 0.224 & 0.268 & 7.1 & 2.64 & 1,090 & 404 \\
ACT & Towels & 0.265 & 0.103 & 5.8 & 1.49 & 1,222 & 316 \\
ACT & Spoons & 0.343 & 0.285 & 8.0 & 3.00 & 1,414 & 530 \\
GR00T & Batteries & 0.219 & 0.234 & 8.0 & 2.64 & 1,075 & 355 \\
GR00T & Scissors & 0.113 & 0.120 & 7.3 & 1.75 & 629 & 151 \\
GR00T & Towels & 0.389 & 0.096 & 6.9 & 1.56 & 1,492 & 340 \\
GR00T & Spoons & 0.280 & 0.336 & 8.0 & 3.35 & 1,265 & 530 \\
OpenPI & Batteries & 0.189 & 0.212 & 8.0 & 2.48 & 962 & 299 \\
OpenPI & Scissors & 0.170 & 0.203 & 7.9 & 2.40 & 887 & 270 \\
OpenPI & Towels & 0.398 & 0.168 & 7.2 & 2.04 & 1,504 & 425 \\
OpenPI & Spoons & 0.404 & 0.273 & 8.0 & 2.91 & 1,512 & 550 \\
SmolVLA & Batteries & 0.029 & 0.123 & 8.0 & 1.86 & 179 & 42 \\
SmolVLA & Scissors & 0.052 & 0.093 & 7.4 & 1.59 & 310 & 67 \\
SmolVLA & Towels & 0.045 & 0.128 & 5.8 & 1.61 & 269 & 75 \\
SmolVLA & Spoons & 0.134 & 0.291 & 8.0 & 3.04 & 727 & 276 \\
\end{longtable}

A worked example: ACT on Batteries, \(p = 0.177\), \(\rho = 0.241\), \(J = 8\), so
\(\mathrm{deff} = 1 + 7 \times 0.241 = 2.69\). Then
\(n_{\text{ops}} = 2(1.96+0.84)^2 \times 0.177 \times 0.823 / 0.05^2 = 915\), and episodes
\(= 915 \times 2.69/8 = 308\). At \(\tau = 30\) s, where both \(\rho\) and \(p\) fall, the same rule gives a median of
157 (range 26--263); those rows are not printed here, and their inputs --- \(p\), \(\rho\), \(J\), deff,
\(n_{\text{ops}}\), episodes --- are the \texttt{tau\ =\ 30} block of \texttt{results/budget.csv}, so the arithmetic is
checkable at both thresholds. The threshold is itself a design decision, and the budget must name it.

Three estimands are routinely conflated here, and they answer different questions:

\begin{itemize}
\tightlist
\item
  \textbf{A \(\pm 5\) pp Wilson interval on one arm} (p ≈ 0.7) needs about 380 \textbf{rollouts} --- a one-sample
  precision statement, no clustering correction.
\item
  \textbf{A 5 pp paired difference by McNemar} needs 600--1500 \textbf{paired rollouts per cell} --- a paired design,
  where the pairing is the source of efficiency.
\item
  \textbf{Our 311} is an \textbf{unpaired two-arm per-cell episode count} at \(p \approx 0.35\), \(\rho \approx 0.24\),
  \(\delta = 5\) pp.
\end{itemize}

The three should be quoted side by side, never substituted for one another.

Two corollaries survive:

\begin{enumerate}
\def\labelenumi{\arabic{enumi}.}
\tightlist
\item
  \textbf{For a fixed item budget, longer episodes are worse} --- subject to the cost ratio in §4.2, where the optimum
  is an interior \(J^{*}\).
\item
  \textbf{Report \(n_{\text{eff}}\), not \(N\).} A cell table that prints episodes, items, \(p\), \(\rho\), deff and
  \(n_{\text{eff}}\) lets a reader compute the standard error the reported rate actually has. This costs one extra column and removes an entire class of over-confident rankings. It is the same move as Liu's graded fraction \cite{liu2026silent} one level down: the graded fraction asks how many episodes were scored; the effective size asks how many of the scored are independent.
\end{enumerate}

\section{5 What this changes for the field}\label{what-this-changes-for-the-field}

The reading is general: \textbf{any benchmark that prints a per-cell rate can print \(n_{\text{eff}}\) beside \(N\) ---
until it does, its rate is a count.} PhAIL is used as the worked case because, as far as we can tell, it is the first
release whose artifacts make that column computable exactly rather than assumed; a benchmark that cannot yet compute it
can still publish an interval or a bound, and a benchmark that publishes neither is asking readers to assume
independence. The standard itself --- the thirteen clauses of EEO-ERS --- is set out in Appendix A. Three
of those clauses need machinery that this section supplies: a compliance ladder for benchmarks whose artifacts are
weaker than PhAIL's, and a reading of that ladder on two weaker releases --- one whose cell is the cluster, one whose
published dispersion is not the object the rung needs (§5.1); a statement of which parts of our result are portable and
which are measurements of one fixture (§5.2); and the clauses that follow from the object-level and distance-level
instabilities (§5.3).

\subsection{\texorpdfstring{5.1 Four levels of compliance, because most benchmarks cannot measure
\(\rho\)}{5.1 Four levels of compliance, because most benchmarks cannot measure \textbackslash rho}}\label{four-levels-of-compliance-because-most-benchmarks-cannot-measure-rho}

PhAIL can be measured exactly because it publishes per-item placement timestamps and reviewed annotations. Most VLA
benchmarks publish a success rate per (policy, task) and a rollout count, and nothing that would let a third party
estimate clustering. A standard that said ``report \(\hat\rho\) and \(n_{\text{eff}}\)'' without an alternative would
therefore be a standard for PhAIL alone. The ladder below is the alternative, and it is what makes the recommendation
portable (Table 9).

\begin{itemize}
\tightlist
\item
  \textbf{Level A --- exact.} Inputs: per-trial binary outcomes, the identifier of the cluster each belongs to (episode,
  cell), and the timestamps that fix the clock. Outputs:
  \(\hat\rho = (\mathrm{MSB}-\mathrm{MSW})/(\mathrm{MSB}+(n_0-1)\mathrm{MSW})\) with \(n_0 = (N-\sum_i n_i^2/N)/(m-1)\)
  over \(m\) clusters and \(N\) operations; \(\mathrm{deff} = 1+(J-1)\hat\rho\); \(n_{\text{eff}} = N/\mathrm{deff}\),
  since \(N\) is already the operation count (Table 10: 240 operations at \(\mathrm{deff}=2.4\) carry 100); and an
  interval on \(\rho\) from an episode bootstrap (2,000 replicates here, §3.2, Table 1). This is PhAIL. It is the only
  rung at which the \emph{clock} can be checked as well as the estimand, because the analyst can vary the clock and the
  cluster and watch the number move (§3.3), and the only one at which the design effect is computed per cell from raw
  rows rather than from counts.
\item
  \textbf{Level A- --- aggregate-exact.} Inputs: per-cluster counts --- \(n_i\) trials and \(s_i\) successes in cluster
  \(i\) --- and nothing finer. Outputs: the same three numbers, exactly. For a binary outcome the within-cluster mean
  square is pinned by the rates, \(\mathrm{MSW} = \sum_i n_i\hat p_i(1-\hat p_i)/\sum_i(n_i-1)\), so the counts already
  carry everything the estimator needs except the between-cluster dispersion, which is what \(\mathrm{MSB}\) measures;
  \(n_0\) follows from the \(n_i\), and an interval comes from resampling clusters rather than trials. This is
  identification rather than arithmetic: a dispersion \emph{ratio} assembled from the same rates can be an algebraic
  identity, but \(\mathrm{MSB}\) is the free component that \(\rho\) divides. What the rung cannot check is the clock
  --- the release's own definition of the event is taken as given --- so here the estimand is declared, not verified. It
  is the best most releases can do today, and the one RoboTwin's per-task table is read at below.
\item
  \textbf{Level B --- retrospective.} Inputs: a published per-cell rate \(\hat p\), its \emph{cluster-robust} standard
  error \(\mathrm{SE}_{\text{clust}}\), the number of clusters \(k\), and the operation count \(n\). Outputs, with no
  knowledge of \(\rho\): step 1, the independent-benchmark standard error
  \(\mathrm{SE}_{\text{ind}} = \sqrt{\hat p(1-\hat p)/n}\); step 2, the effective size
  \(\mathrm{ESS} = n\,(\mathrm{SE}_{\text{ind}}/\mathrm{SE}_{\text{clust}})^2 = n/\mathrm{deff}\), the standard
  meta-analytic route when the ICC is not reported \cite{mckenzie2024,chaplin2023}; step 3, an interval by the delta method on the log
  ratio, \(\mathrm{ESS}\exp(\pm 1.96\sigma)\) with
  \(\sigma \simeq 2\,\mathrm{SE}(\mathrm{SE}_{\text{clust}})/\mathrm{SE}_{\text{clust}}\), or by bootstrapping the
  published estimate. The second route in the literature \cite{granholm2026} inverts the same data differently --- it searches for
  the pair \((n_{\text{eff}}, p_{\text{eff}})\) that reproduces both the reported proportion and its clustered standard
  error, which is the count-scaling relation written as an optimisation rather than a ratio --- and the two agree when
  the working correlation is exchangeable. \textbf{The condition is stated plainly}: this rung requires that the
  published result carry a clustered standard error; a benchmark that published only a binomial one cannot enter at
  Level B, whatever else it releases.
\item
  \textbf{Level C --- certified floor.} Inputs: the number of clusters \(k\) and the trial count \(N\), and nothing
  finer. What it certifies: \(k\) observations, and no evidence for more than \(k\). The structural fact is that \(n_{\text{eff}}\)
  lies in \([k,\,N]\) --- as \(\rho \to 1\) the effective size tends to \(k\), and as \(\rho \to 0\) it tends to \(N\)
  --- so \(k\) is the floor and not a ceiling, and where the count falls inside that interval is exactly what \(\rho\)
  would say and what the release does not. A report at this rung therefore prints ``our 240 operations across 30
  episodes certify 30 independent observations, and the release carries no evidence that the count rises above them.''
  That is the weakest compliant rung, and still a strictly better statement than \(n = 240\) dressed as evidence, but
  note what the number is: a statement about what may be claimed, not about the value. \textbf{One limit must be stated
  with it, because the rung is otherwise easy to abuse: a certified floor is a floor on claims, not a licence to
  design.} Reporting that a cell certifies \(k\) observations says how little the report can stand behind; designing an
  experiment is the opposite kind of act, and a design needs an \emph{estimate} of \(\rho\) --- borrowed from a
  comparable benchmark if necessary --- because a budget built on a floor cannot fail and therefore cannot be checked.
  §4.1's design clause therefore uses an estimated upper bound (Table 2), never this structural one: \(k\) tells a
  reader the least a table can be credited with, \(\rho_{\text{hi}}\) tells an operator how many episodes to run.
\end{itemize}

\needspace{11\baselineskip}
\textbf{Table 9.} Compliance ladder for the \(n_{\text{eff}}\) clause: what the benchmark must publish, what the analyst
can then compute, and what remains unverifiable at each rung.
\nopagebreak[4]

\begin{longtable}[]{@{}
  >{\raggedright\arraybackslash}p{(\columnwidth - 6\tabcolsep) * \real{0.1562}}
  >{\raggedright\arraybackslash}p{(\columnwidth - 6\tabcolsep) * \real{0.2188}}
  >{\raggedright\arraybackslash}p{(\columnwidth - 6\tabcolsep) * \real{0.2500}}
  >{\raggedright\arraybackslash}p{(\columnwidth - 6\tabcolsep) * \real{0.3750}}@{}}
\toprule\noalign{}
\begin{minipage}[b]{\linewidth}\raggedright
Rung
\end{minipage} & \begin{minipage}[b]{\linewidth}\raggedright
Benchmark must publish
\end{minipage} & \begin{minipage}[b]{\linewidth}\raggedright
Analyst can then compute
\end{minipage} & \begin{minipage}[b]{\linewidth}\raggedright
Unverifiable
\end{minipage} \\
\midrule\noalign{}
\endhead
\bottomrule\noalign{}
\endlastfoot
A, exact & per-trial outcomes, cluster ids, timestamps & \(\rho\), deff, \(n_{\text{eff}}\), cluster-bootstrap CI; clock
and estimand both checkable & the process: pre-registration, blinding, annotator identity \\
A-, aggregate-exact & per-cluster counts \((n_i, s_i)\) & the same three numbers, exactly; interval by cluster bootstrap
& the clock, and with it the estimand \\
B, retrospective & rate, clustered SE, \(k\) and \(n\) & \(n\,(\mathrm{SE}_{\text{ind}}/\mathrm{SE}_{\text{clust}})^2\) & the
correlation model \\
C, certified floor & counts \(k\) and \(N\) & \(k\) certified; \(n_{\text{eff}}\) in \([k, N]\) unidentified &
everything above \(k\) \\
\end{longtable}

\needspace{12\baselineskip}
\textbf{Table 10.} The same report read at each rung. A benchmark publishes ``30 episodes per cell, 240 operations,
success rate \(0.35 \pm 0.03\), binomial SE''. Each row is what a rung can honestly print from that release, with the
artifact that moves the report one rung up; the illustration adds a clustered SE of 0.06 at Level B, per-cluster counts
at Level A-, and per-trial rows with \(\hat\rho = 0.20\) at Level A. \(n_{\text{eff}}\) is in operation-equivalents in every row; at Level C its floor is \(k\), numerically the episode count, because at \(\rho = 1\) each episode contributes exactly one independent observation. The 240 operations remain unidentified, so the half-width that follows is a ceiling (0.171) rather than a floor --- 30 operation-equivalents can do no worse than that, and where the count actually sits inside \([30, 240]\) operation-equivalents is what \(\rho\) would say and what the release does not. Level B's bracket is the §5.1 delta method applied literally: with \(k = 30\)
clusters, \(\mathrm{SE}(\mathrm{SE}_{\text{clust}}) = 0.06/\sqrt{2(k-1)} = 0.0079\), so \(\sigma = 0.26\) and
\(\mathrm{ESS}\exp(\pm1.96\sigma)\) maps 63 to {[}38, 106{]} --- a narrower bracket would require more clusters than the
release reports, not a better estimate of \(\rho\). The A- row is the rung the same release reaches by publishing
per-cluster counts: identical numbers, because for a binary outcome the counts pin \(\mathrm{MSW}\) and \(\rho\)
exactly, but the clock is then taken on trust rather than checked.
\nopagebreak[4]

\begin{longtable}[]{@{}
  >{\raggedright\arraybackslash}p{(\columnwidth - 6\tabcolsep) * \real{0.2137}}
  >{\raggedright\arraybackslash}p{(\columnwidth - 6\tabcolsep) * \real{0.2977}}
  >{\raggedright\arraybackslash}p{(\columnwidth - 6\tabcolsep) * \real{0.1908}}
  >{\raggedright\arraybackslash}p{(\columnwidth - 6\tabcolsep) * \real{0.2977}}@{}}
\toprule\noalign{}
\begin{minipage}[b]{\linewidth}\raggedright
Rung
\end{minipage} & \begin{minipage}[b]{\linewidth}\raggedright
\(n_{\text{eff}}\) (95\%)
\end{minipage} & \begin{minipage}[b]{\linewidth}\raggedright
half-width (95\%)
\end{minipage} & \begin{minipage}[b]{\linewidth}\raggedright
To climb one rung
\end{minipage} \\
\midrule\noalign{}
\endhead
\bottomrule\noalign{}
\endlastfoot
C, certified floor & \(\ge\) 30 (240 unidentified) & \(\le\) 0.171 & clustered SE, or per-cluster counts \\
B, retrospective & 63 {[}38, 106{]} & 0.118 & per-cluster counts \\
A-, aggregate-exact & 100 & 0.093 & per-trial rows with timestamps \\
A, exact & 100 & 0.093 & \textemdash{} (pre-registration and blind scoring are attested at every rung, not artifacts) \\
\end{longtable}

The ladder also gives the standard a way to grow: a benchmark at Level C that later releases per-cluster counts moves to
A- without changing its reported rates, only its reported precision, and one that later releases timestamps moves to A.
That is the property that makes a reporting standard adoptable --- the cost of compliance falls over time rather than
being paid up front.

\needspace{6\baselineskip}

\textbf{The ladder reads a second release shape, and what it lands on is the fourth reading.} RoboTwin 2.0 \cite{chen2025robotwin} is a
bimanual manipulation benchmark built on the SAPIEN simulator --- not a video-generation suite --- with 50 dual-arm
tasks generated from the RoboTwin-OD library of 731 objects in 147 categories, instantiated on five embodiments
(Aloha-AgileX, ARX-X5, Piper, Franka Panda, UR5-WSG), with policies trained on the Aloha platform and scored under five
domain-randomisation axes (clutter, lighting, background, tabletop height, instruction wording), and two evaluation settings that differ only in those axes: Easy, which is clean, and Hard, which is domain-randomised, with training held identical across the two (\cite{chen2025robotwin}, appendix K, whose caption names them ``clean vs randomised''). Every per-setting statement below rests on that mapping; the released tables label the axis Easy/Hard, not clean/randomised, and we read Easy as clean and Hard as randomised. Its protocol is 50 tasks × 100 episodes per (policy, task), and each run writes
\texttt{eval\_result/\{task\}/\{policy\}/\{config\}/\{ckpt\}/\{timestamp\}/\_result.txt} beside a structured JSON/CSV
export carrying per-episode success and failure reasons. Its artifacts reach the aggregate-exact rung: the per-task
counts are enough to recover \(\rho\) exactly, and nothing finer than the task is released. \textbf{Its cell, though, is
a task, and a task is a single cluster.} Every (policy, task) cell contains exactly one cluster, so the 100 rollouts
share their task by construction; if they are independent given the task, the cell's own rate rests on 100 independent
trials and carries no design effect at all. What \(\rho\) measures here is the \emph{between-task} share --- the
task-level signal a leaderboard is trying to report --- and it enters when the 50 task rates are averaged into the suite
number. That is not PhAIL's nesting transposed; it is PhAIL's fourth reading, cells as clusters (§4.3), at a different
scale: four objects there, 50 heterogeneous tasks here.

\textbf{What the number buys is a statement about the suite, not about a cell.} RoboTwin does not publish per-episode
rows, so \(\rho\) was computed from its two per-task tables with the §3.2 estimator, which for a binary outcome needs
only the counts; at 1 \% resolution with \(n = 100\) the transcription is lossless, a rate of \(k\) \% being exactly
\(k\) successes in 100. Pooled over the ten policy-by-setting strata --- as a ratio of summed mean squares,
\(\sum(\mathrm{MSB}-\mathrm{MSW})/\sum(\mathrm{MSB}+(n-1)\mathrm{MSW})\), not an average of ten correlations, with
intervals from a task-level bootstrap (B = 2,000, the 50 tasks resampled jointly in every stratum) ---
\(\hat\rho = 0.336\) {[}0.26, 0.40{]}, spanning 0.12--0.47. The embodiment-by-pipeline grid gives a higher value, 0.458
{[}0.37, 0.52{]}, which does not overlap the policy interval: that grid scores a different outcome (expert-code data
generation rather than policy success) on a different axis, so the two grids draw on different variance sources, and the
non-overlap is informative rather than a failed replication. Averaged on Fisher's z scale instead, the ten policy strata
give 0.28 {[}0.21, 0.33{]}, 17 \% below the variance-ratio value; the strata differ in base rate, and the pooled figure
is the ICC of the stratified data rather than the mean of ten correlations, which is why both are printed and the
variance ratio is the one used. Randomisation reduces the value by about 40 \% (0.37 clean against 0.22 randomised),
because perturbing the scene moves variance inside the task.

At 100 rollouts per task the design effect is 34.3, and what follows from it is a sentence about the suite: one task
contributes 2.9 rollout-equivalents to the 50-task mean --- 0.03 of its own count --- and that contribution saturates at
\(1/\rho \approx 3.0\), so running the same task 100 times or 1,000 times buys almost the same amount. The five thousand
rollouts carry 146 effective ones: more than the 50 tasks, far fewer than the count, and 50 is a floor they cannot fall
below. \textbf{The precision of that leaderboard is bought by adding tasks, not by adding rollouts to tasks} --- the
opposite prescription to PhAIL's, where a cell holds 26--47 episodes and the bill is paid in episodes. The per-cell
reading must not be transplanted: ``a 100-rollout cell carries three effective rollouts'' would be the move §4.4 already
names as wrong in ``20 attempts \(\approx\) 1.7'', because here the cell and the cluster are the same object. In PhAIL's fourth reading the same formula turns 20 attempts into 7.9 attempt-equivalents, 0.40 of a cell. Two factors move in RoboTwin, and the share \(1/\mathrm{deff}\) contains both: \(\rho\) rises from 0.080 to 0.336 and \(J\) from 20 to 100, and together they take the share to 0.03. The task count does not enter that formula at all --- it enters the suite's precision --- so the decomposition matters: at matched \(J = 20\) the larger \(\rho\) alone would give \(1/(1+19 \times 0.336) = 0.135\), and it is the hundred-fold rollouts per task that deliver the rest. The structure is unchanged and the value moved, 0.080 to 0.336 --- a reading, not a nesting, which is the portability claim this section can actually support.

\textbf{A reported standard deviation is not a clustered standard error.} RoboDojo-RealEval \cite{chen2026robodojo} sits one step below
the retrospective rung, and it is the release most likely to be mistaken for compliance: 18 real-world tasks on three
bimanual platforms, 10 trials per policy per task, every trial recorded and scored independently by three evaluators
under a double-blind protocol with the trial score the mean of the three, and leaderboard entries that report a mean
with a standard deviation taken over three repeated evaluations (three seeds on the simulation track). Three different
objects are being called a ``±'' there, and only one of them can be turned into a variance ratio. The spread across
evaluators is measurement noise \emph{inside} a trial: it describes the scoring of one outcome, not the correlation
between outcomes. The spread across repeated rounds describes the reproducibility of an aggregate,
\(\sqrt{\mathrm{Var}(\bar p)}\), and \(\rho\) can be recovered from it only if each round is a fresh set of rollouts and
the trials inside a round are independent --- the assumption the exercise is meant to test. An SD estimated from three
replicates also carries a relative standard error near 50 \%, so even the right object at that sample size would bracket
the effect it measures by a factor of about two. The rung requires something narrower and more specific than any of
this: a clustered standard error, published as such, together with the number of clusters it was computed from.
RoboDojo's release certifies only the structural floor --- 180 trials over 18 tasks, so at least 18 independent
task-level observations --- and for a per-task statement the floor collapses to one, because a single task is a single
cluster: ten trials inside one cluster certify nothing about the population of tasks. Its standard deviations are the
\emph{minimum input condition} for Level B rather than an entry into it, and the release itself shows why the two
objects differ: three repeated real-world rounds vary by at most 1.3 points in overall success rate, while one task
(store\_in\_safe) showed a 23-point standard deviation under \(\pi_{0.5}\). That is the distinction the clause has to
keep making, because it is the one readers are most willing to blur: a benchmark can report a dispersion without
reporting the clustering that produced it.

\needspace{12\baselineskip}
\textbf{Table 11.} The same clause read on three release shapes: the trial and cluster units, the estimand each release
reports, the correlation its artifacts support, and the rung those artifacts reach. The PhAIL row is the worked case of
§3--4 --- a participant-average per-cell rate with episodes as clusters; the RoboTwin row is a cluster-average suite
mean whose cells \emph{are} the clusters, so its \(\rho\) is the between-cell share and its design effect is a property
of the suite, not of a cell; the RoboDojo row has no \(\rho\) to report, only a certified floor. deff depends on \(J\)
and on the cluster definition, so the rows are read for their columns and not as a quality ranking.
\nopagebreak[4]

\begin{longtable}[]{@{}
  >{\raggedright\arraybackslash}p{(\columnwidth - 12\tabcolsep) * \real{0.1129}}
  >{\raggedright\arraybackslash}p{(\columnwidth - 12\tabcolsep) * \real{0.1452}}
  >{\raggedright\arraybackslash}p{(\columnwidth - 12\tabcolsep) * \real{0.2823}}
  >{\raggedright\arraybackslash}p{(\columnwidth - 12\tabcolsep) * \real{0.0887}}
  >{\raggedright\arraybackslash}p{(\columnwidth - 12\tabcolsep) * \real{0.1210}}
  >{\raggedright\arraybackslash}p{(\columnwidth - 12\tabcolsep) * \real{0.1371}}
  >{\raggedright\arraybackslash}p{(\columnwidth - 12\tabcolsep) * \real{0.1129}}@{}}
\toprule\noalign{}
\begin{minipage}[b]{\linewidth}\raggedright
Release
\end{minipage} & \begin{minipage}[b]{\linewidth}\raggedright
trials \(\subset\) clusters
\end{minipage} & \begin{minipage}[b]{\linewidth}\raggedright
the estimand it reports
\end{minipage} & \begin{minipage}[b]{\linewidth}\raggedright
\(\hat\rho\)
\end{minipage} & \begin{minipage}[b]{\linewidth}\raggedright
deff (\(J\))
\end{minipage} & \begin{minipage}[b]{\linewidth}\raggedright
\(n_{\text{eff}}\)
\end{minipage} & \begin{minipage}[b]{\linewidth}\raggedright
rung
\end{minipage} \\
\midrule\noalign{}
\endhead
\bottomrule\noalign{}
\endlastfoot
PhAIL v1.0 & operation \(\subset\) episode & participant-average cell rate & 0.198 & 2.4 (8) & 240→100 & A, exact \\
RoboTwin & rollout \(\subset\) task & cluster-average suite mean & 0.336 & 34.3 (100) & 5,000→146 & A- \\
RoboDojo & trial \(\subset\) task & cluster-average suite mean & n/a & --- (10) & \(\ge\) 18 of 180 & C \\
\end{longtable}

What this buys is one step in the portability argument and nothing more: the ladder is now read on a release whose cell
is the cluster and whose reported quantity is a suite mean, so the second demonstration covers the fourth reading at
scale rather than a second nesting. It does not buy a second measurement of PhAIL's per-cell quantity, and it does not
make either supplement a substitute for the worked case --- RoboTwin's cell is a task and PhAIL's is a (policy, object)
pair, so the two correlations answer different questions, which is exactly why both are useful.

\subsection{5.2 What is portable, and what is a measurement of one
fixture}\label{what-is-portable-and-what-is-a-measurement-of-one-fixture}

The single-fixture limitation is usually handled as a caveat. It is better handled as a distinction, because the paper's
claims split cleanly into two layers and only one of them needs PhAIL to be representative.

\begin{itemize}
\tightlist
\item
  \textbf{Portable: the structure.} The saturation law \(n_{\text{eff}} = J/(1+(J-1)\rho) \to 1/\rho\); the composition
  of the budget rule, \(n_{\text{episodes}} = n_{\text{ops}} \cdot \mathrm{deff}/J\); the interior optimum
  \(J^{*} = \sqrt{(c_0/c_1)(1-\rho)/\rho}\); and the fact that \(\rho\) is a property of the triple (trial unit, cluster
  unit, estimand) rather than of the benchmark. The last of these is no longer only an argument: §5.1 applies the same
  triple to a 50-task suite whose cells are the clusters and obtains \(\rho = 0.34\) against PhAIL's 0.080 --- the same
  reading at a different scale, where the value moves with how heterogeneous the cells are. None of these depends on the
  value of \(\rho\); they depend only on \(\rho > 0\) and on the nesting that produces it. A benchmark with
  \(\rho = 0.5\) gets different numbers from the same formulas, not different formulas.
\item
  \textbf{PhAIL-specific: the values.} The 16 estimates (0.093--0.336, median 0.207), the four-reading ladder
  (0.66--0.71 / 0.284 / 0.198 / 0.080), the episode bills (42--550 at \(\tau = 60\) s), and the detection levels. These
  are measurements of four policies on one fixture with one primitive, and a benchmark with longer horizons or more
  object diversity would plausibly show a larger \(\rho\) and therefore larger bills.
\end{itemize}

The consequence for the standard is a change of what it asks. It does not ask benchmarks to converge on \(\rho = 0.2\);
it asks them to report \emph{their} \(\rho\) and the budget that follows from it. Our value then plays the role it
should: as far as we can tell the first exactly measured instance of a quantity every benchmark has, and a calibration
point against which a benchmark's own number can be sanity-checked. Bifrost's practitioner guide is the useful external
contrast --- it recommends roughly 50 rollouts per task and 500 per suite for LIBERO-style suites, and its intervals are binomial Wilson intervals with no design-effect correction \cite{bifrost2026eval,bifrost2026trials}. The recommendation is the empirical version of what this paper derives: the number is in the right range for a near-independent cell, and it carries no label saying so. Two recent audits mark the boundary of what a reporting standard can reach. Chen et al.
\cite{chen2026faster} audit seven VLA benchmarks, report 22 implementation bugs and four design
limitations, and show that repairs can reverse method rankings --- a report can be fully
compliant and still measure the wrong event, which is why the standard requires the clock and
the booking rule to be declared even though it cannot verify the checker. Tan et al.
\cite{tan2026harness} find that no top-20 entry on two coding-agent leaderboards carries the
matched comparisons its claimed harness advantage would need, and price a clean comparison at
28 and 20 runs. Both are cited as read, not recomputed: neither release ships per-run data to
us. The standard's answer is the same in both cases --- declare what the artifacts support,
and let the reader see what they do not.

\subsection{5.3 The clauses that follow from the two
instabilities}\label{the-clauses-that-follow-from-the-two-instabilities}

Two findings in §4 are usually read as weaknesses. Both become clauses instead.

\textbf{Object budgets are intervals, not rankings.} The object ordering of \(\rho\) flips under manual review (§4.1),
so any budget hung on a rank is fragile: spoons moves from 0.297 to 0.135 under restriction, and the reviewed bound sits
inside the mixed one. The clause is therefore to design on the upper confidence bound of the ICC, taking the more
conservative cohort where the two disagree, and to print the budget as an interval (Table 2: spoons 529--686, batteries
303--415). This is the practice the trial literature already recommends \cite{donner2000,campbell2000}, and it converts an unstable ranking
into a budget that survives the instability: the cost of over-budgeting is episodes, the cost of under-budgeting is a
confidently wrong ranking.

\textbf{Metric choice is conditional on the pair, and the standard must not promise 80\% power it does not have.} ``Use
a distributional test'' is false as a general instruction and true as a conditional one (Table 6). For two policies
expected to be close --- the only comparison where the choice changes a decision --- macro-KS is ahead of a threshold at
every budget tested, but neither reaches 80\% detection inside 60 episodes per cell: the close-pair curve runs 0.14,
0.24, 0.42, 0.54, 0.75 against 0.10, 0.15, 0.18, 0.30, 0.31. A standard that said ``macro-KS from about 20 episodes
upward'' would therefore read as a claim that 20 episodes buy a decision, which the data do not support. The clause is
instead: report the ordering advantage, report the interval, and state the budget at which 80\% would be reached rather
than implying that it has been. For two policies far apart, a binomial threshold on scored items saturates by \(N = 20\)
and the distributional statistic adds cost without adding a decision.

\subsection{5.4 What a release of this shape should do}\label{what-a-release-of-this-shape-should-do}

Nothing in the protocol of the release measured here needs to change, and nothing below says it ran too few episodes.
One extra column changes what the numbers mean. The list is written for a release whose artifacts are as complete as
this one's, so the bracketed figures are this fixture's, not a requirement; a benchmark at Level C does the same thing
with the rows it can reach.

\begin{itemize}
\tightlist
\item
  \textbf{The headline ranking stands}, and so do the episode-clustered CIs the release already reports. A reader who
  recomputes a binomial interval from the operation count will be too confident by
  \(\sqrt{\mathrm{deff}} \approx 1.5\)--1.8.
\item
  \textbf{Add an \(n_{\text{eff}}\) column to the leaderboard}, with the estimand named: episodes as clusters for the
  per-cell rate, cells as clusters for the board average. It is the single change with the largest effect on how the
  table is read, and it is cheap: episodes, items, \(p\), \(\rho\), deff, \(n_{\text{eff}}\).
\item
  \textbf{Per-object budgets, hung on the base rate and bounded on the ICC.} The episode bill spans 42--550 across
  cells, and \(p(1-p)\) spans a factor of 8.55 against 1.94 for \(\mathrm{deff}/J\): the spread is mostly a base-rate
  spread, which is the stable half of the recommendation, because \(p\) is estimated from hundreds of operations and
  does not move when the cohort changes. Budget per object, quote the base rate it assumes, and design on the ICC's
  upper bound rather than its point value or its rank (§4.1, Table 2).
\item
  \textbf{Say which clock, and which estimand.} The interval clock and the item clock give different \(\rho\), different
  base rates and different detection rates from the same episodes; the per-cell rate and the board average are
  participant-average and cluster-average quantities of the same data, differing by a factor of 2.5 in \(\rho\).
  ``Operations'' without a clock is ambiguous exactly where the ambiguity is expensive.
\item
  \textbf{The published 380 is rollouts, not operations}, and 600--1500 is paired; our 311 is neither (§4.6).
\item
  \textbf{The sample-efficiency conclusion should be quoted with its statistic, its null and its budget.} On close pairs
  the ordering replicates at every budget we tested; the level does not, and neither statistic reaches 80\% detection
  within 60 episodes per cell (best close-pair value 0.75 for macro-KS). The published 0.90 is a distributional
  statistic under its own null; our calibrated counterpart is 0.68, of which about five points came from \(p\)-value
  resolution rather than from the metric. Quoting 0.90 without saying which statistic, which null and which budget
  produced it invites a plan that the metric cannot deliver.
\end{itemize}

\section{6 Limitations}\label{limitations}

\begin{itemize}
\tightlist
\item
  \textbf{Single benchmark, single embodiment.} PhAIL is one fixture, one arm, one primitive. The layered reading of
  §5.2 is what this limitation permits: the structural claims --- the saturation law, the composition of the budget
  rule, the interior optimum --- are functions of \(\rho\) and of the nesting, not of PhAIL, whereas every number in
  Tables 1, 2, 5 and 8 is a measurement on one fixture. The median 0.2 item-level ICC is therefore a calibration point
  and not a universal constant; a benchmark with more object diversity or longer horizons would plausibly show a larger
  \(\rho\), and with it larger bills. We do not claim otherwise anywhere, and the standard is written to ask for the
  reader's \(\rho\) rather than ours.
\item
  \textbf{One clock is reconstructed, not run.} The interval clock's per-operation outcomes are rebuilt from released
  timestamps, and the reset cost \(c_0\) in §4.2 is an assumption rather than a logged quantity.
\item
  \textbf{Bookkeeping and level differences.} Our item clock is a fraction of scored items, not a KM estimate over
  inter-operation intervals. The ICC is invariant to the ghost convention; the absolute rates are not, and we do not
  compare them across papers. This is also the main reason the binary detection levels do not reproduce (§4.5).
\item
  \textbf{Cohort composition.} 399 of 594 episodes carry manual annotations, and manual review is concentrated on the
  messy episodes; the restricted estimate (median 0.118) is 40\% below the mixed one (0.207), and the object ordering
  flips. We report both rather than re-weighting: weighting by annotation source would require a model of why episodes
  were flagged, which the release does not provide.
\item
  \textbf{Unstable cells.} 26--47 episodes per cell is enough for a median of 0.2 to be visible and not enough for a
  per-cell ranking: 95\% intervals are about 0.2 wide and overlap heavily across objects. Cell-level claims in Table 1
  are estimates, not verdicts.
\item
  \textbf{Small numbers of clusters at two levels.} Each per-cell ICC rests on 26--47 episodes; the board-level
  statement in Table 3's last row rests on 16 cells. Cluster-robust inference is anti-conservative when clusters are few
  --- the regime that inflates Type-I error in cluster trials with fewer than about 40 clusters \cite{kahan2016} --- so the
  cell-level correction inherits that direction and the 16-cell row should be read as a description of this grid, not as
  a general claim about benchmark averages. The cell-level direction is one reason the binary Type-I column sits at
  0.040--0.070 rather than at 0.050.
\item
  \textbf{Boundary cells.} Constant-outcome cells have undefined \(\rho\); we flag and exclude them (§3.2). At
  \(\tau = 30\) s several cells approach the boundary and the ICC drops to a mean of 0.10 --- partly a real shortening
  of the between-episode spread, partly the mechanical dependence of a binary ICC on a low marginal rate. Any
  \(\tau\)-swept comparison should carry \(p\) alongside \(\rho\).
\item
  \textbf{Cluster size is informative on one clock, and the two analyses separate there.} The item clock's \(J_i\) is
  set by protocol and exogenous; the interval clock's count is an outcome --- an item that is never placed emits no
  interval, so successful episodes carry 8.3 intervals against 5.6 for failures. Under that condition the size-weighted
  and equal-weighted analyses answer different questions \cite{kahan2023,kahan2024}, and Table 4 measures how far apart they are: 0.198
  against 0.196 on the item clock (mean shift 0.006, largest cell 0.046) and 0.284 against 0.206 on the interval clock
  (mean shift 0.096, largest cell 0.240 --- at \(J = 8\) that cell's two readings are \(\mathrm{deff}\) 5.06 and 3.38, a
  difference of 1.68 and a 50\% larger episode bill, while the means give 2.99 against 2.44). The direction matters and
  is stated in one place rather than hedged: the size-weighted interval value is the larger one, so budgets and power
  claims built on it over-provision --- safe --- whereas a table reporting the equal-weighted 0.206 for a per-cell rate
  would claim about a quarter more precision than that estimand carries. The item clock is unaffected, which is what an
  exogenous cluster size predicts. An interval-clock design effect in another benchmark should carry the same two
  analyses, which is now a clause of the standard (Appendix A, clause 7) and a method with its own literature \cite{blette2026}.
\item
  \textbf{The estimate \(\hat\rho\) is treated as known in Table 8, and deliberately not in Table 2.} At 26--47 episodes
  per cell the interval on \(\rho\) is about 0.2 wide, so the point rule in Table 8 is a point rule. The design clause
  (§4.1, Table 2) uses the upper bound instead. Run on the cell-level bounds printed in Table 1's CI column, the same
  formula (\(n_{\text{ops}} = 2(z_{0.975}+z_{0.8})^2 p(1-p)/\delta^2\), then \(n_{\text{ops}}\,\mathrm{deff}/J\)) gives
  a median of \textbf{419} episodes and a maximum of \textbf{737}, against 311 and 550 on the point estimates; taking
  the larger of the two cohorts' bounds cell by cell gives 445 and 737. Table 2's object-level program, which pools the
  four policies before taking a bound, prints 415/288/447/686 --- a different aggregation of the same data, and the two
  are not one number.
\item
  \textbf{The KS \(p\)-value is a choice, not a theorem.} \(\mathrm{deff}\) is exact for a mean; \(\sup_t|F_a-F_b|\) is
  not, and an effective-\(n\) substitution has no warrant. We report the permutation \(p\)-value (Table 7) at
  \(B = 999\), which is calibrated to 0.050--0.075 and costs the level: 0.68 instead of 0.90 at \(N = 30\) --- a 0.27 gap at \(B = 50\), of which the grid accounts for about five points and the statistic's level and definition the other 0.22. A coarser grid is a quieter failure than a wrong variance --- at \(B = 50\) the attainable Type-I rate is capped at
  \(2/51 = 0.039\), which reads as conservatism and costs about five detection points --- so the rule is
  \(p = (1+\#)/(B+1)\) with \(B \ge 999\) and the grid stated. A bootstrap-centred null would land nearer the published
  figure; we did not adopt it because we could not verify its size.
\item
  \textbf{Extrapolating a constant \(\rho\).} The cost model and the ``longer episodes are worse'' corollary assume
  \(\rho\) does not change with \(J\). Taking an 8-item cell to 16 items at fixed \(\rho\) would raise
  \(n_{\text{eff}}\) by about 18\%; if \(\rho\) itself grows with episode length, that gain is an upper bound.
\end{itemize}

\section{7 Reproducibility}\label{reproducibility}

Everything in this report is recomputed from public artifacts by scripts in \texttt{analysis/}:

\begin{longtable}[]{@{}
  >{\raggedright\arraybackslash}p{(\columnwidth - 2\tabcolsep) * \real{0.5000}}
  >{\raggedright\arraybackslash}p{(\columnwidth - 2\tabcolsep) * \real{0.5000}}@{}}
\toprule\noalign{}
\begin{minipage}[b]{\linewidth}\raggedright
Script
\end{minipage} & \begin{minipage}[b]{\linewidth}\raggedright
Produces
\end{minipage} \\
\midrule\noalign{}
\endhead
\bottomrule\noalign{}
\endlastfoot
\texttt{build\_dataset.py} & \texttt{analysis/phail\_episodes.csv} --- one row per episode, item count, operator success
count, placement timestamps \\
\texttt{compute\_icc.py} & \texttt{results/phail\_icc.csv}, \texttt{results/phail\_icc\_manual.csv}; refuses a cell whose item-clock rate falls as \(\tau\) grows \\
\texttt{eeo\_estimand.py} & \texttt{results/eeo\_icc.csv} --- the cross-benchmark ICC of §4.4, from \texttt{data/eeo-2026-11-30/attempts.csv}; the script's three other tables belong to the errata record of 2026-12-06 and are not cited in this document \\
\texttt{clock\_estimand.py} & \texttt{results/clock\_icc.csv}, \texttt{results/pooled\_rho.csv},
\texttt{results/discernibility\_clock.csv} \\
\texttt{discernibility.py} & \texttt{results/discernibility.csv} (200 trials × 6 pairs × 5 budgets, 50 permutations; KS
column superseded below) \\
\texttt{calibration.py} & binary rows of \texttt{results/null\_calibration.csv}, plus
\texttt{variance\_decomposition.csv} \\
\texttt{calibration\_ks.py} & macro-KS rows of \texttt{results/null\_calibration.csv} (100 splits × 50 permutations;
superseded below) \\
\texttt{ks\_resolution.py} & \texttt{results/ks\_type1\_b999.csv}, \texttt{results/discernibility\_b999.csv} --- the
same experiments at \(B = 999\) with \(p = (1+\#)/(B+1)\); source of Table 5's KS column and Table 7's second KS row \\
\texttt{budget.py} & \texttt{results/budget.csv} \\
\texttt{robotwin\_icc.py} & \texttt{results/robotwin\_task\_icc.csv}, \texttt{results/robotwin\_summary.csv} --- the
trial-in-task ICC of §5.1, from \texttt{data/robotwin\_appendixK.csv} and \texttt{data/robotwin\_appendixL.csv} (the
published per-task tables of \cite{chen2025robotwin}, transcribed at 1 \% resolution) \\
\texttt{phail\_stats.py} & the estimator itself --- ICC(1) on clustered binary vectors, the episode bootstrap of §3.2, the KM pairs of §3.1 --- imported by every script above \\
\texttt{check\_numbers.py} & nothing; exits non-zero if a number printed in this document does not trace to \texttt{results/} or to \texttt{analysis/number\_allowlist.txt} \\
\texttt{tables.py} & all eleven tables in this document, read from the CSVs above \\
\texttt{make\_figures.py} & \texttt{figures/fig1}--\texttt{fig4} \\
\end{longtable}

The package is public at \texttt{github.com/Embodied-Evaluation-Observatory/EEO-PhAIL-analysis}, at commit
\texttt{b3922fc4be5d0ce25385a3bb3ee05f796aaf6988}; \texttt{build.sh} regenerates every table and figure from
the fixtures beside it, and the printed values reproduce to the last digit shown. This is the same obligation
ERS-5 places on a release, applied to this report: the commit is named, the scripts are public, and the
tolerance is stated rather than implied.

Inputs: \texttt{github.com/Positronic-Robotics/phail-paper} at the release commit, plus the PhAIL v1.0 metadata mirror
(174 MB of JSON sidecars; no parquet, no video). The metadata is read-only; no robot was run and no policy re-trained.
Seeds are fixed; the ICC bootstrap is 2,000 replicates, the detection-rate experiment 200 outer trials (100 for the
macro-KS rerun at \(B = 999\)), the null calibration 400 splits per cell for the binary rows and 200 for the KS rows,
and the macro-KS columns 999 permutations with \(p = (1+\#)/(B+1)\) --- the earlier 50-permutation pass is kept in the
package because the difference between the two is a result of this paper, not a correction to it. Subsampling is with
replacement throughout, including where \(N\) exceeds a cell's episode count.

Published numbers are quoted from \texttt{paper/phail-paper.tex}: §5.2 and Table 4 for the published detection rates,
appendix H for the raw-time ICC (0.66--0.71) and the \(D \approx 2.25\) calibration, appendix J for the null calibration
(mean 0.060), and the power appendix for the 380-rollout Wilson figure and the 600--1500 paired McNemar budget. Where
our recomputation differs, the difference is stated in the text rather than smoothed over.

\section{Appendix A: The EEO Reporting Standard (EEO-ERS), informative
summary}\label{appendix-a-the-eeo-reporting-standard-eeo-ers-informative-summary}

The standard now exists separately, as \textbf{EEO-ERS 0.11.0-draft} (Embodied Evaluation Observatory,
\texttt{github.com/Embodied-Evaluation-Observatory/EEO-ERS}, DOI minted per tag; the concept DOI
\texttt{10.5281/zenodo.24982254} resolves to the current version, 0.11.0-draft is
\texttt{10.5281/zenodo.25541158}, and 0.10.0-draft, the release that
first carried all thirteen clauses, is \texttt{10.5281/zenodo.25322878}): thirteen clauses, \textbf{ERS-1} \ldots{} \textbf{ERS-13}, with normative terms
in ERS-0, a clause-by-rung matrix, a JSON schema for the conformance report and a validator that recomputes what
can be recomputed. This appendix is its informative summary: each clause is stated with the measurement that
motivates it, where this paper has one. Where the two differ, the standard governs; a benchmark can conform by
reading EEO-ERS alone, which is the property that makes a standard adoptable.

ERS-0 fixes the vocabulary and, in 0.10, also the boundary. The standard governs binary endpoints. A report whose
only outcomes are continuous --- latent prediction error, effective rank, spectral statistics, distance to a goal
in representation space --- has no trial unit, cannot be assembled into a conformance report, and must not claim
conformance; a report carrying both kinds of outcome names the binary endpoint its downstream decision consumes,
and that endpoint is the trial unit. A cell is not a cluster by default: whether it is one follows from the
estimand, and assuming it is produces most of the level errors this series has had to correct.

\begin{enumerate}
\def\labelenumi{\arabic{enumi}.}
\tightlist
\item
  \textbf{Declare the triple before the number.} Every reported rate states its trial unit, cluster unit, cell,
  estimand (per-cell rate or population average; participant-average or cluster-average where they differ), clock
  \(\tau\) and booking rule (censoring or ghost) --- and must not print a rate whose triple is recoverable only from
  the code. When the cell is the cluster the report says so, and presents the between-cell share as what it is. A
  rate measured on a system with more than one moving part also says whether the claim is about the system as run or
  about one of its parts (\texttt{triple.attribution}): a component-level claim obliges a run that removes that
  component --- same seeds, component ablated --- and without one the number belongs to the composite and is
  reported as the composite's. Absent the field, the claim is read as the composite's, which is the conservative
  reading (§3.3).
\item
  \textbf{Print the effective-size column.} Beside \(N\), print \(J\), \(\hat\rho\) with its interval, deff and
  \(n_{\text{eff}}\), with the standard error computed at the cluster level rather than at the operation level. This
  is the paper's central recommendation and the only one that changes how a leaderboard is read (§4.1, Table 1).
\item
  \textbf{Pre-register the scoring.} Fix the metric, the threshold and the analysis plan before the results are seen,
  and publish the exclusion and cohort rules with the release. §4.1's cohort flip is not a defect of PhAIL but a
  demonstration of what an unregistered cohort rule can do to an ordering.
\item
  \textbf{Ship artifacts sufficient for third-party recomputation.} The minimum set that makes Level A possible is
  per-trial outcomes, the nesting identifier (which episode each operation belongs to), and the timestamps that define
  the clock. A schema and a version for it, so a consumer can parse the release without reading a paper (§7).
\item
  \textbf{Make the headline recomputable.} Pin the commit, publish the seeds and the scripts, and state the tolerance
  within which the headline reproduces. A number that cannot be recomputed is an anecdote with a decimal point (§7).
\item
  \textbf{Calibrate the null and print the table.} Report empirical Type-I rates for every test used, on a same-model
  split, at the resolution actually used --- with the resolution itself stated, since a \(p\)-grid can cap the
  attainable rate below \(\alpha\) (§4.5, Table 7). The rule is \(p = (1+\#)/(B+1)\) with \(B \ge 999\).
\item
  \textbf{State annotation provenance and run the sensitivity.} Report what fraction of trials carry manual review, the
  disagreement rate between review and classifier, and the headline recomputed on each subpopulation. Where cluster size
  can be an outcome rather than a design choice, test whether size predicts the outcome and report the equal-weighted
  estimate alongside (§4.3, Table 4).
\item
  \textbf{Handle the degenerate cells explicitly.} Constant-outcome cells, all-failure baselines and cells that approach
  the boundary must be flagged rather than silently dropped, and the rule for flagging them printed (§3.2).
\item
  \textbf{Report at the rung you can reach, say which, and do not spend the bound.} Level A, A-, B or C (§5.1, Table 9),
  with the estimator named. A Level C report is compliant and honest; a Level A report presented without its estimand is
  neither. The Level C number is what a table can be credited with, not what it is worth, and it is never a basis for a
  budget: design uses an estimated \(\rho\) and its upper bound (§4.1, Table 2), because a number that cannot fail
  cannot be checked.
\item
  \textbf{Version the standard and open it to comment.} Each release of the standard carries a version, each reported
  result cites the version it followed, and the standard's own changes are public and reviewable --- the same discipline
  the standard asks of its users.
\item
  \textbf{Calibrate the judge before you trust the number.} Where any outcome, rate or cell verdict is produced by an
  automated judge, the report publishes a calibration table for it: a human reference (cases labelled by a person, or
  labelled by a model and adjudicated by a person, in which case the adjudication protocol is printed), the labelled
  cases as a bound artifact, the \(2\times2\) counts, chance-corrected agreement \(\kappa\) with its interval
  \emph{and that interval's width}, raw agreement, and both one-sided error rates --- because \(\kappa\) is symmetric
  and the direction of the error is the whole risk. Where more than one person labelled, human--human \(\kappa\) is
  printed as the ceiling the judge is read against. A judge scoring above its own label set is a warning about the
  labels, not a result about the judge.
\item
  \textbf{Name the planner and print its budget.} Where a rate depends on planning with a learned world model, the
  report declares the interface (\texttt{search}, \texttt{direct} or \texttt{guarded}), the budget as candidate
  sequences per decision \(K \times I\), whether the planner is adaptive or early-stopping and what it actually spent,
  the horizon, the replan rule, and the hardware behind any latency it prints. Success is reported per interface, the
  headline names the mode it comes from, and a speed-up prints both numbers it divides and says which one it used.
  The budget must multiply: a \(K \times I\) that does not is a phrase, and a ratio computed on a budget the planner
  never spends is an overstatement with a decimal point. A success rate printed without \(K\) and \(I\) is a statement
  about a planner and a model, attributed to the model.
\item
  \textbf{Report seed dispersion and declare the floor.} A headline from stochastic training runs reports the number of
  seeds and every per-seed value, is the declared aggregate of them, and declares the ledger it came from: how many runs
  were started, how many reported, what was excluded and why, and by which rule the reported run was chosen
  (\texttt{all}, \texttt{best\_of\_k} with its \(k\) and rank, \texttt{last}, \texttt{fixed\_seed}) --- the rule is
  disclosed and not judged. A cell with no successes prints its one-sided upper bound \(1-0.05^{1/n_{\mathrm{eff}}}\),
  and a cell with no failures prints \(0.05^{1/n_{\mathrm{eff}}}\): a count of zero is a bound, not a zero, and
  \(n_{\mathrm{eff}}\) is the effective size ERS-2 requires rather than the operation count --- 240 operations inside
  30 episodes that all succeeded print \(0.905\), not \(0.988\), and a 0-of-240 cell over the same 30 episodes
  prints \(0.0950\), not \(0.0124\); where ERS-2 falls to its floor form --- a constant outcome, \(k < 2\), or
  Rung C --- \(n_{\mathrm{eff}}\) is the cell's \(k\), which every rung prints. The count is scaled to that
  size and rounded down, so the conversion from operations to effective trials can lower a bound but never
  raise one. A cell whose one-sided lower bound reaches
  0.95 carries \texttt{at\_floor} together with its \(n_{\mathrm{eff}}\), because the trigger point moves with it ---
  99 of 100, 234 of 240, 1 917 of 2 000. Below 59 \emph{effective} trials the floor is unreachable ---
  \(0.05^{1/n} \ge 0.95\) gives \(n \ge \ln 0.05/\ln 0.95 = 58.4\), and that end is exact at every size --- so such
  a cell prints \texttt{attainable\_max} or \texttt{floor\_unreachable} instead of leaving the blank to be read as a low
  level; 240 operations at a design effect of 8 are 30 effective trials and cannot reach it, while the same operations
  at a design effect of 2.4 are 100 and can. The bound is exact for independent trials at that size; the clustering
  correction is a variance-matched approximation, and coverage under dependence is not claimed. The name is namespaced rather than shared: ERS-6's \texttt{type1[].attainable\_max} is the largest \(p\) a
  \(B\)-replicate grid can print below \(\alpha\), while ERS-13's \texttt{cells[].attainable\_max} is a rate's ceiling
  under a zero count, \(0.05^{1/n_{\mathrm{eff}}}\) --- two objects, two parents in the schema, one name. A comparison between two arms rests on a test or on the difference's own interval, never on the overlap of the
  two marginal intervals: 0 of 10 and 5 of 10 have overlapping exact intervals and a one-sided \(p = 0.016\). A run
  diagnostic prints its threshold and one category per seed.
\end{enumerate}

The ladder in §5.1 and the clauses above are the two halves of one document:
the clauses say what to report, the ladder says how much of it a benchmark can currently deliver. EEO-ERS is written to
be adopted by any release able to reach Level A, and to be joined at Level C by benchmarks whose artifacts are thinner,
moving up as their releases improve; the smallest first step is one column and one table (ERS-2, ERS-6) and nothing
else. ERS-11 to ERS-13 are conditional in the same sense the rung is: they apply where a release scores with a model
judge, plans with a learned world model, or claims stability across seeds, and are silent elsewhere. That is the design
rule of the standard --- a clause that fires only where its object exists can be adopted by a benchmark that has none of
the three.

\end{document}